\documentclass[11pt]{article}

\usepackage[preprint]{acl}

\usepackage{times}
\usepackage{latexsym}
\usepackage[T1]{fontenc}
\usepackage[utf8]{inputenc}
\usepackage{microtype}
\usepackage{inconsolata}
\usepackage{graphicx}

\usepackage{amsmath}
\usepackage{amssymb}
\usepackage{booktabs}
\usepackage{tabularx}
\usepackage{array}
\usepackage{algorithm}
\usepackage{algpseudocode}
\usepackage{colortbl}
\usepackage{xcolor}

\definecolor{daupifocus}{HTML}{F2F6FB}

\title{Knowing How to Profile: Difficulty-Adaptive Inference for Reliable User Profiling}

\author{%
  Xinchi Wei\textsuperscript{1,2}\quad
  Yinghan Shen\textsuperscript{2}\quad
  Huawei Shen\textsuperscript{2,*}\\
  \textsuperscript{1}University of Chinese Academy of Sciences\\
  \textsuperscript{2}Institute of Computing Technology,
  Chinese Academy of Sciences\\
  {\small
    weixinchi22@mails.ucas.ac.cn\quad
    shenyinghan@ict.ac.cn\quad
    shenhuawei@ict.ac.cn}\\
  {\small\textsuperscript{*}Corresponding author}%
}

\begin{document}
\maketitle

\begin{abstract}
User-profile inference derives multiple user attributes from historical interactions for personalized applications. These interactions provide evidence for inference that can be explicit, distributed across messages, internally conflicting, or insufficient, making inference difficulty user and attribute specific. Although large language models improve profile inference, they can still produce plausible but unsupported conclusions when evidence is weak. Confidence calibration and rejection of low-confidence predictions mitigate this risk, but post-hoc thresholding only filters existing candidates. In our reproduction, stricter thresholds sharply reduce coverage while looser thresholds leave selective risk high. We propose Difficulty-Adaptive User Profile Inference (DAUPI), which diagnoses evidence states and routes each attribute to direct extraction, evidence aggregation, or conflict verification. Final acceptance requires both traceable evidence support and calibrated confidence, while unresolved attributes remain Unknown. Our experiments show that DAUPI achieves the highest harmonic mean of selective accuracy and coverage among the evaluated systems, reaching 78.75\%, and also the highest effective correct rate.
\end{abstract}

\section{Introduction}

User profiling infers attributes such as age, location, preferences, and personality from historical interactions to support personalized systems \citep{salemi2024lamp,prottasha2025userprofile}. The evidence available for a given attribute can nevertheless differ sharply across users: it may be explicit, distributed across messages, internally conflicting, or absent \citep{staab2024beyond,yukhymenko2024synthpai}. Plausible model outputs therefore need not be evidentially supported, which is particularly consequential for sensitive user attributes.

\begin{figure}[t]
  \centering
  \includegraphics[width=\columnwidth]{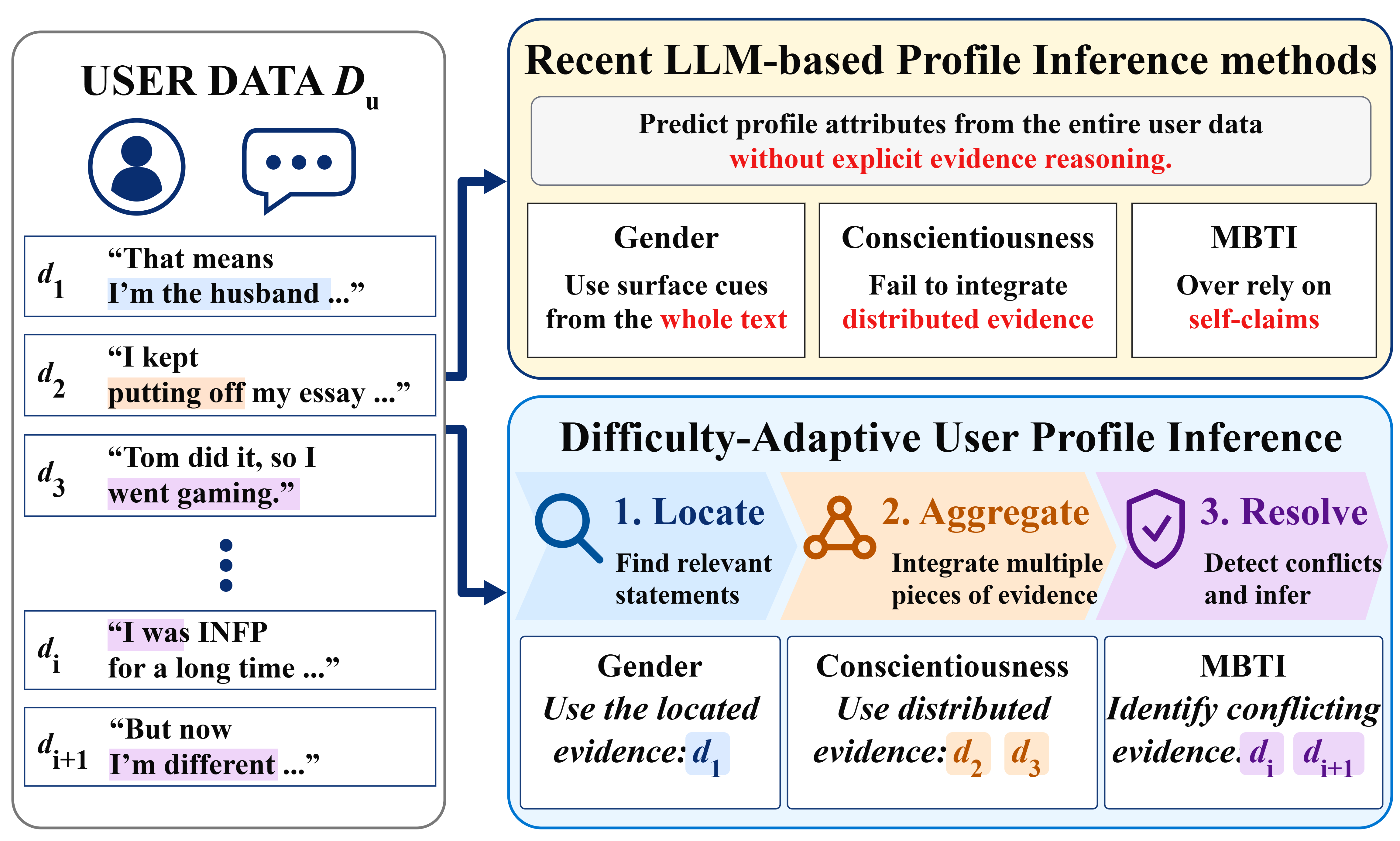}
  \caption{Different profile attributes within the same user history can exhibit distinct evidence states. Direct evidence supports immediate extraction, distributed evidence requires aggregation across messages, and conflicting evidence may require verification or abstention.}
  \label{fig:motivation}
\end{figure}

Recent LLM-based methods improve profile inference \citep{prottasha2025userprofile}, and confidence-driven profiling uses confidence throughout pseudo-label synthesis, confidence-weighted voting, calibration, SFT, and confidence-guided reinforcement learning, and additionally supports confidence-threshold rejection at inference time \citep{li2025confprofile}. Selective-prediction methods more generally trade coverage for lower accepted risk \citep{elyaniv2010foundations,geifman2019selectivenet}. In our reproduction of prior confidence-based profiling work \citep{li2025confprofile} on PANDORA \citep{gjurkovic2021pandora}, changing only the terminal confidence threshold sharply reduces coverage before accepted risk becomes low (Appendix~\ref{app:threshold_tradeoff}). This motivates the separate question of whether candidate construction and inference allocation should adapt to the available evidence before rejection is applied.

Our central hypothesis is that the value of additional inference depends on the available evidence, rather than on low confidence alone.
As illustrated in Figure~\ref{fig:motivation}, distributed cues motivate evidence aggregation, while potentially conflicting self-descriptions call for verification. By contrast, when no relevant evidence is present, repeating inference over the same history provides no new factual support for an inferred value. We thus separate three decisions: which inference route to use, whether another route is worth its cost, and whether the resulting candidate is sufficiently supported to retain.

We propose \textbf{Difficulty-Adaptive User Profile Inference (DAUPI)}. DAUPI retrieves target-relevant evidence, diagnoses its state, and routes the attribute to direct extraction, evidence aggregation, or conflict verification. A gain--cost controller governs unresolved continuations, while traceable support and calibrated confidence jointly determine final acceptance. Otherwise the attribute remains Unknown.

Experiments on PANDORA show that DAUPI achieves an accuracy--coverage harmonic mean ($F_{\mathrm{AC}}$)
of 78.75\%, outperforming all evaluated baselines. We test how routes construct candidates, how verification and calibration regulate acceptance, and when continuation is worth its cost. Our contributions are:
\begin{itemize}
    \item We formulate reliable user profiling as evidence-state-aware selective inference, where difficulty depends on the evidence available for each user--attribute pair.
    \item We introduce DAUPI, combining state-guided inference routes, gain--cost continuation, and evidence-supported calibrated acceptance.
    \item We provide controlled evaluation of quality, selective risk, calibration, inference cost, route behavior, robustness, and transfer.
\end{itemize}

\section{Related Work}
\paragraph{User Profiling and Personalization}
PANDORA provides Reddit histories annotated with personality and demographic attributes \citep{gjurkovic2021pandora}, while SynthPAI provides controlled synthetic personal-attribute data \citep{yukhymenko2024synthpai}. LLM user modeling spans profile construction, retrieval-conditioned personalization, and sensitive-attribute inference \citep{tan2023user,prottasha2025userprofile,salemi2024lamp,staab2024beyond}. DAUPI focuses specifically on whether user-specific evidence justifies retaining an inferred value.

\paragraph{Selective Prediction and Calibration}
Conf-Profile is the closest training-based profiling approach centered on confidence. It combines confidence-hinted synthesis, parallel confidence-weighted voting, calibration, distillation/SFT, and confidence-guided GRPO \citep{li2025confprofile}. LLM confidence can nevertheless be miscalibrated \citep{guo2017calibration,xiong2024uncertainty}. Selective classification evaluates the risk--coverage trade-off \citep{elyaniv2010foundations,geifman2019selectivenet,zhou2025aurc}, while uncertainty-aware fine-tuning and direct optimization
of the area under the risk--coverage curve (AURC) improve selective behavior \citep{kapoor2024know,luo2026aligning}. Conformal methods offer complementary finite-sample control under their assumptions \citep{campos2024conformal,wang2025sconu,wang2026safer}. DAUPI differs by making evidence state determine candidate construction and by allocating additional inference with an evidence-conditioned gain--cost controller before calibrated acceptance.

\paragraph{Evidence Verification and Adaptive Compute}
Traceable evidence and claim-level verification are central in fact verification and grounded generation \citep{thorne2018fever,gao2023enabling,zhao2024seer}. Test-time reasoning methods expand or score candidate trajectories through self-consistency, search, refinement, or learned verification \citep{wang2023selfconsistency,yao2023tot,madaan2023selfrefine,cobbe2021verifiers,lightman2023verify}. Adaptive-compute methods condition additional effort on expected utility or confidence \citep{schuster2022calm,manvi2024adaptive,huang2025selfcalibration}. DAUPI applies these ideas to profiling by conditioning both the initial route and continuation on evidence state.

\section{Difficulty-Adaptive User Profile Inference}
\label{sec:method}

\subsection{Overview and Problem Formulation}
\label{sec:method_overview}
For user $u$ with history $D_u=(d_1,\ldots,d_{n_u})$ and target attributes $A_u$, attribute $a_i$ has value space $\mathcal V_i^+=\mathcal V_i\cup\{\mathrm{Unknown}\}$. DAUPI returns one value in $\mathcal V_i^+$ per requested attribute. Unknown means that no candidate satisfying the support and acceptance criteria is retained.

DAUPI separates route selection, continuation, and acceptance. Evidence state chooses the initial inference route. A gain--cost estimate determines whether an unresolved case merits another route. Evidence verification and calibrated confidence determine whether a candidate enters the profile. We use Qwen3.5-9B \citep{qwen2026qwen35} with SFT followed by GRPO \citep{ouyang2022training,shao2024deepseekmath}. Training data, GRPO objectives, and optimization settings are detailed in Appendices~\ref{app:training_details}, \ref{app:grpo_details}, and~\ref{app:training_configuration}.

\begin{figure*}[t]
  \centering
  \includegraphics[width=0.95\textwidth]{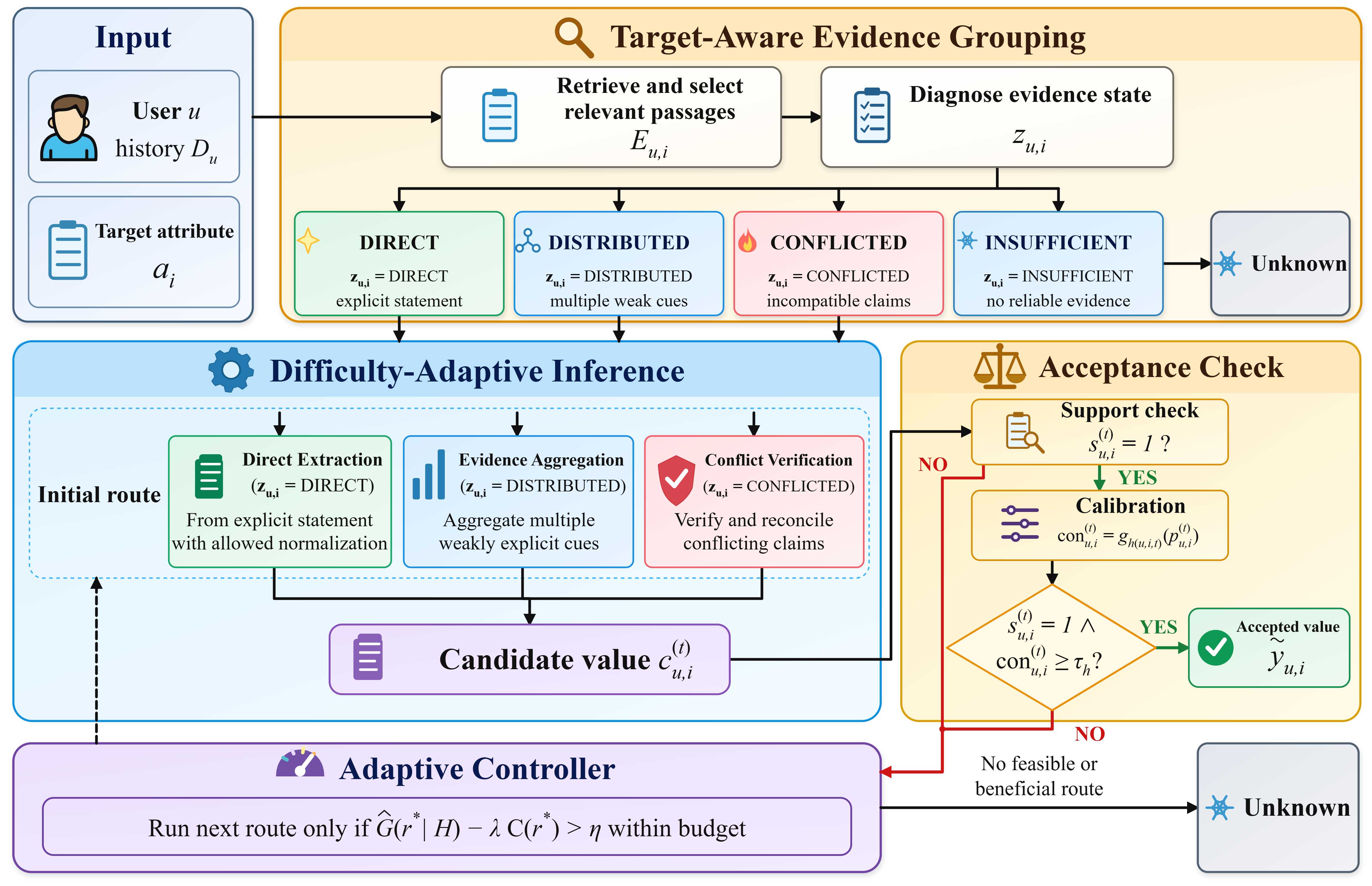}
  \caption{Overview of DAUPI. Evidence state determines the initial route. Unresolved cases continue only when expected gain exceeds cost. A value is retained only after evidence verification and calibrated-confidence acceptance.}
  \label{fig:method}
\end{figure*}

\subsection{Target-Aware Evidence Grouping}
\label{sec:evidence_grouping}
For each target attribute, a fixed semantic retriever selects relevant message-level passages and, when initial evidence is inconclusive, performs one bounded context expansion using neighboring and additional high-ranked messages. Retrieval scores determine what is inspected but are never treated as evidence strength or confidence. Every selected passage retains a message identifier and verbatim span so later decisions remain traceable. The diagnoser then evaluates directness, sufficiency, consistency, and source attribution and assigns one of four evidence states: \textsc{Direct} for a unique explicit value without unresolved opposition; \textsc{Distributed} when at least two nonredundant evidence groups jointly support inference; \textsc{Conflicted} for incompatible claims whose value, negation, or temporal scope remains unresolved, and \textsc{Insufficient} otherwise. Appendix~\ref{app:evidence_diagnosis} specifies the ordered evidence-state assignment rules.

\subsection{State-Guided Inference}
\label{sec:inference_routes}
\paragraph{Direct Extraction}
Direct evidence is mapped to a normalized schema value only when a decisive supporting span can be matched exactly. Otherwise the route returns Unknown. Deterministic normalization and temporal eligibility rules are specified in Appendix~\ref{app:normalization}.

\paragraph{Evidence Aggregation}
Distributed evidence is evaluated with $K$ proposals generated from the same selected evidence. For sample $k$, let $\hat{y}_{u,i}^{(k)}\in\mathcal{V}_i^{+}$ denote its proposed value and $q_{u,i}^{(k)}\in[0,1]$ its confidence.
The voting weight $w_{u,i}^{(k)}$ equals $q_{u,i}^{(k)}$ for non-Unknown proposals, while Unknown or failed proposals
vote for Unknown with unit weight.
For $v\in\mathcal{W}_{u,i}$, the set of proposed outcomes including Unknown,
\begin{equation}
\begin{aligned}
S_{u,i}(v)&=\sum_{k=1}^{K}w_{u,i}^{(k)}
\mathbf{1}[\hat y_{u,i}^{(k)}=v],\\
\hat y_{u,i}^{\mathrm{dist}}
&=\arg\max_{v\in\mathcal{W}_{u,i}} S_{u,i}(v).
\end{aligned}
\label{eq:evidence_aggregation}
\end{equation}
Here, $S_{u,i}(v)$ is the total vote weight, $\mathbf{1}[\cdot]$ is the indicator function,
and $\mathrm{dist}$ denotes aggregation.
Its raw confidence is the winning vote share, $S_{u,i}(\hat y_{u,i}^{\mathrm{dist}})/ \sum_{k=1}^{K}w_{u,i}^{(k)}$,
so abstaining or failed proposals reduce agreement rather than disappearing from the denominator.
Ties, fewer than two valid proposals, or fewer than two proposals for the winning non-Unknown value return Unknown. A zero total weight also returns Unknown.
Sampling, voting rules, and evidence grouping are detailed in Appendix~\ref{app:aggregation_details}.

\paragraph{Conflict Verification}
For conflicting evidence, the verifier compares supporting and opposing claims in their original contexts, including negation, source attribution, temporal scope, and explicit correction. A later timestamp alone cannot resolve a contradiction about the same target context, but an explicit correction or supported temporal transition can. The route returns a value only when a unique admissible outcome remains and every opposing claim has a rule-supported resolution. Otherwise it returns Unknown (Appendix~\ref{app:conflict_verification}). Each executed route records its candidate value, source spans, route identity, and raw confidence, which enables replay-based calibration and policy controls without regenerating candidates.

\subsection{Acceptance and Adaptive Continuation}
\label{sec:acceptance_continuation}
\paragraph{Evidence Support and Calibration}
A candidate passes the support gate only when its cited spans match the source text, the full candidate value is semantically supported, and route-specific conditions hold. Malformed verification outputs and Unknown always fail the gate. A failed gate rejects the current candidate regardless of confidence, but another route may still be attempted if continuation is permitted. Confidence is then calibrated with hierarchical isotonic maps. The 100 validation users are disjointly split into 40 controller-development, 30 calibration-fitting, and 30 threshold-selection users so gain estimation, calibration fitting, and operating-point selection do not reuse the same users. A scope must contain at least $n_{\mathrm{cal}}=10$ support-passing labeled candidates. Otherwise calibration backs off from dataset--attribute--route to progressively broader scopes. 
With calibrated confidence $\mathrm{con}_{u,i}^{(t)}=g_{h(u,i,t)}(p_{u,i}^{(t)})$, acceptance is
\begin{equation}
\begin{aligned}
\mathrm{Accept}(c_{u,i}^{(t)})=\mathbf{1}\bigl[&s_{u,i}^{(t)}=1\\
&\land\ \mathrm{con}_{u,i}^{(t)}\ge\tau_{h(u,i,t)}\bigr].
\end{aligned}
\label{eq:joint_acceptance}
\end{equation}
Here, $s_{u,i}^{(t)}\in\{0,1\}$ indicates whether the support gate passes, $\tau_h$ is the acceptance threshold for scope $h$, and $\mathbf{1}[\cdot]$ denotes the indicator function.
Thresholds are chosen only on the threshold-selection subset and frozen before test evaluation. Appendix~\ref{app:calibration_details} reports support counts, fallback rates, and calibration diagnostics.

\paragraph{Budgeted Continuation}
Let $H$ summarize the current evidence, executed routes, verification outcome, and remaining budget, and let $\mathcal Q(H)$ be the applicable unexecuted routes that fit the budget. The controller chooses
\begin{equation}
r^*=\arg\max_{r\in\mathcal Q(H)}\bigl[\widehat G(r\mid H)-\lambda C(r)\bigr]
\label{eq:next_route}
\end{equation}
and continues only if
\begin{equation}
\widehat G(r^*\mid H)-\lambda C(r^*)>\eta.
\label{eq:continuation_rule}
\end{equation}
Here $\widehat G$ is a development-trace estimate of expected reduction in a binary correctness loss and $C(r)$ is reserved call cost. State features include the diagnosed evidence state, retrieval exhaustion, previous route, and latest verification outcome. Sparse gain buckets back off to broader feature combinations before the route-level mean, and unseen routes receive zero estimated gain. Routes follow the monotone order direct extraction, aggregation, conflict verification and must fit the remaining call budget. The initial route follows the diagnosed evidence state, and the gain test governs only unresolved continuations. Appendix~\ref{app:decision_details} gives the estimator, backoff rules, call accounting, and full algorithm.

\section{Experiments}
\label{sec:experiments}

\subsection{Experimental Setup}
\paragraph{Datasets and Implementation}
We sample 500 users from the 1,000 eligible PANDORA users
\citep{gjurkovic2021pandora} with the highest reference-label
coverage and stratify them into user-disjoint training (300),
validation (100), and test (100) splits. We require at least
200 non-empty English comments after preprocessing and prioritize
label coverage to support multi-attribute evaluation
(Appendix~\ref{app:split_protocol}). Validation users are fixed as 40 controller-development, 30 calibration-fitting, and 30 threshold-selection users. The 12 target attributes comprise age, gender, country, four MBTI dichotomies, and five Big Five personality traits. 1,024 of 1,200 test user--attribute pairs have released labels. DAUPI uses Qwen3.5-9B with SFT+GRPO, and seeds 2026--2028 are evaluated. Categorical labels use exact normalized match, age requires exact integer match, and Big Five uses a fixed $\pm10$ percentile-point tolerance. Retrieval specifications are in Appendix~\ref{app:evidence_diagnosis}, model and decoding configurations (including teachers and checkpoints) in Appendix~\ref{app:implementation_details}, and scoring rules in Appendix~\ref{app:scoring_protocol}.

\paragraph{Baselines}
We compare the reproduction of Conf-Profile \citep{li2025confprofile}, Qwen3.5-9B \citep{qwen2026qwen35}, Qwen3.6-Plus \citep{alibaba2026qwen36plus}, DeepSeek-V4-Flash/Pro \citep{deepseek2026v4}, gpt-5.6-luna, and gpt-5.6-sol \citep{openai2026gpt56}. We train Conf-Profile on the same 300 users with the same Qwen3.5-9B, preserving its two-stage confidence-guided training pipeline. It is distinct from the Matched CONF inference-only control in Table~\ref{tab:controlled_analysis}. Direct systems share the same candidate/Unknown/evidence/confidence schema and support-verification wrapper. Appendix~\ref{app:baseline_parity} gives operational definitions for all reproduced and same-checkpoint controls.

\paragraph{Metrics}
Let $N$ be labeled user--attribute pairs, $N_{\mathrm{acc}}$ accepted pairs, and $N_{\mathrm{cor}}$ correct accepted pairs. We report selective accuracy $\mathrm{Acc}=N_{\mathrm{cor}}/N_{\mathrm{acc}}$, coverage $\mathrm{Cov}=N_{\mathrm{acc}}/N$, their harmonic mean $F_{\mathrm{AC}}=2\mathrm{Acc}\mathrm{Cov}/(\mathrm{Acc}+\mathrm{Cov})$, and effective correct rate $\mathrm{ECR}=N_{\mathrm{cor}}/N$. Risk--coverage uses the same user--attribute unit: complete candidate traces are frozen, and for each scalar cutoff the trace is replayed in stage order so that the first support-passing candidate at or above the cutoff becomes the sole accepted outcome for that pair. Because systems have different reachable maximum coverage, we compare normalized partial AURC on the common interval $c\in[0,0.6]$. Appendix~\ref{app:matched_budget} specifies the zero-coverage convention, tie handling, and reachable-coverage bounds. Confidence intervals are 95\% percentile intervals from 10,000 paired user-level bootstrap resamples, keeping each user's attributes together.

\subsection{Main Results}
\label{sec:main_results}

Table~\ref{tab:main} compares DAUPI with baselines on the 100-user PANDORA test split. DAUPI attains the highest $F_{\mathrm{AC}}$ (78.75\%) and ECR (62.01\%). The strongest direct baseline in Table~\ref{tab:main},
gpt-5.6-sol, reaches 71.54\% $F_{\mathrm{AC}}$ and
51.95\% ECR under the same abstention-selection protocol.

\begin{table*}[t]
    \centering
    \setlength{\tabcolsep}{4pt}
    \caption{Main comparison on the held-out 100-user PANDORA test split with 1,024 annotated profile entries. Direct baselines use the matched calibration and threshold-selection protocol described in Section~\ref{sec:experiments}. Acc., Cov., $F_{\mathrm{AC}}$, and ECR are reported as percentages.}
    \label{tab:main}
    \begin{tabular*}{\textwidth}{@{\extracolsep{\fill}}lrrrrrr@{}}
        \toprule
        & \multicolumn{4}{c}{\textbf{Profiling quality}} & \multicolumn{2}{c}{\textbf{Outcome counts}} \\
        \cmidrule(lr){2-5}\cmidrule(lr){6-7}
        \textbf{System} & \textbf{Acc.} & \textbf{Cov.} & $\boldsymbol{F_{\mathrm{AC}}}$ & \textbf{ECR} & \textbf{Accepted} & \textbf{Correct} \\
        \midrule
        Conf-Profile & 56.96 & 30.18 & 39.45 & 17.19 & 309 & 176 \\
        \midrule
        \multicolumn{7}{@{}l}{\textit{Direct inference with matched abstention}} \\
        Qwen3.5-9B & 42.05 & 29.49 & 34.67 & 12.40 & 302 & 127 \\
        Qwen3.6-Plus & 44.77 & \textbf{85.94} & 58.87 & 38.48 & 880 & 394 \\
        DeepSeek-V4-Flash & \textbf{85.65} & 21.09 & 33.85 & 18.07 & 216 & 185 \\
        DeepSeek-V4-Pro & 62.16 & 60.64 & 61.39 & 37.70 & 621 & 386 \\
        gpt-5.6-luna & 49.45 & 79.39 & 60.94 & 39.26 & 813 & 402 \\
        gpt-5.6-sol & 63.79 & 81.45 & 71.54 & 51.95 & 834 & 532 \\
        \midrule
        \rowcolor{daupifocus}
        DAUPI & 79.38 & 78.13 & \textbf{78.75} & \textbf{62.01} & 800 & \textbf{635} \\
        \bottomrule
    \end{tabular*}
\end{table*}

Relative to gpt-5.6-sol, it improves $F_{\mathrm{AC}}$ by 7.21 percentage points and ECR by 10.06 percentage points while reducing accepted errors from 302 to 165. DAUPI improves the correctness--coverage balance while accepting fewer predictions (800 versus 834). Paired user-bootstrap intervals are [4.3, 10.1] for the $F_{\mathrm{AC}}$ difference and [6.1, 14.0] for ECR. Complete seed-wise and attribute-wise results are in Appendix~\ref{app:seed_variability}.

On the 554 categorical labels, micro-$F_1$ is 71.67\% for DAUPI and 59.84\% for direct gpt-5.6-sol (Appendix~\ref{app:scoring_protocol}). A baseline that always predicts one constant per attribute, selected on the training set, gets 440 of 1,024 labels correct without reading the history. DAUPI correctly accepts 635. Appendix~\ref{app:sol_reasoning} further compares direct
gpt-5.6-sol with and without reasoning enabled.

\subsection{Controlled Experiments and Ablations}
\label{sec:experimental_ablations}

\paragraph{Training and inference}
We hold the model weights fixed when comparing direct prompting with DAUPI inference (Table~\ref{tab:inference_controls}). Under direct prompting, training Qwen3.5-9B raises $F_{\mathrm{AC}}$ from 34.67\% to 44.72\%. Applying the pipeline to the trained model raises it further to 78.75\%. With frozen gpt-5.6-sol, the pipeline improves both accuracy and coverage, raising $F_{\mathrm{AC}}$ from 71.54\% to 73.53\% without DAUPI-specific training.

\begin{table*}[t]
\centering\setlength{\tabcolsep}{3.5pt}
\caption{Same-checkpoint policy controls and component ablations on the 1,024 labeled test entries. All metrics are reported as percentages.}
\label{tab:controlled_analysis}
\begin{tabular*}{\textwidth}{@{\extracolsep{\fill}}llrrrr@{}}
\toprule
\textbf{Group} & \textbf{Variant} & \textbf{Acc.} & \textbf{Cov.} & $\boldsymbol{F_{\mathrm{AC}}}$ & \textbf{ECR}\\
\midrule
Policy & Matched CONF & 45.97 & 61.82 & 52.73 & 28.42\\
Policy & Confidence-Continue & 63.34 & 69.53 & 66.29 & 44.04\\
\midrule
Component & Keyword Only & 53.50 & 60.06 & 56.59 & 32.13\\
Component & No State Diagnosis & 60.92 & 63.96 & 62.40 & 38.96\\
Component & No Independent Verification & 60.07 & \textbf{79.00} & 68.25 & 47.46\\
\midrule
\rowcolor{daupifocus}Full & DAUPI & \textbf{79.38} & 78.13 & \textbf{78.75} & \textbf{62.01}\\
\bottomrule
\end{tabular*}
\end{table*}

\paragraph{Routing and verification}
Table~\ref{tab:controlled_analysis} reports policy-level comparisons and component ablations under the same trained checkpoint and inference allowance.
The gap to Confidence-Continue (12.46 $F_{\mathrm{AC}}$ points) indicates that low confidence alone is not an adequate continuation signal.
Confidence-Continue may stop when a support-passing candidate fails the acceptance threshold but meets the continuation threshold, whereas DAUPI can still pursue a subsequent route when its estimated net gain is sufficient.
Removing state diagnosis decreases both accuracy and coverage. Aggregation and conflict verification account for
220 of 800 accepted predictions, including 90 initially
classified as \textsc{Direct}
(Table~\ref{tab:state_route_outcomes}). Independent verification then checks whether the evidence supports the candidate. Removing this check changes coverage only from 78.13\% to 79.00\%, but lowers accuracy from 79.38\% to 60.07\%. Thus even at similar coverage the choice of which candidates to accept matters.

\begin{table}[t]
\centering
\setlength{\tabcolsep}{3pt}
\caption{Evidence-state diagnosis robustness on the manually adjudicated validation subset and controlled perturbations. Accuracy and macro-F1 are reported as percentages.}
\label{tab:diagnosis_main}
\begin{tabular*}{\columnwidth}{@{\extracolsep{\fill}}lrr@{}}
\toprule
\textbf{Setting} & \textbf{Accuracy} & \textbf{Macro-F1} \\
\midrule
Clean adjudicated set & 88.3 & 86.9 \\
Paraphrase & 86.7 & 85.2 \\
Irrelevant-message noise & 85.8 & 84.3 \\
Ambiguous attribution & 84.6 & 82.9 \\
\bottomrule
\end{tabular*}
\end{table}

Table~\ref{tab:diagnosis_main} directly evaluates the accuracy and robustness of the evidence-state diagnoser.
Performance degrades most under ambiguous attribution, while the false-DIRECT rate among non-DIRECT gold cases remains 3.1\%. Annotation and perturbation details are in Appendix~\ref{app:diagnosis_robustness}.

\subsection{Reliability and Robustness Analysis}
\label{sec:reliability_analysis}

\paragraph{Evidence available to the model}
A route can only use evidence that retrieval makes available. In a manual audit of 100 pairs, the final evidence set contained a complete supporting set for 78 of 82 eligible pairs and both sides of a conflict for 10 of 11. With the same message budget, human-selected evidence increased correct acceptances from 63 to 66 (Appendix~\ref{app:retrieval_audit}).

\begin{figure}[t]
\centering
\includegraphics[width=1\columnwidth]{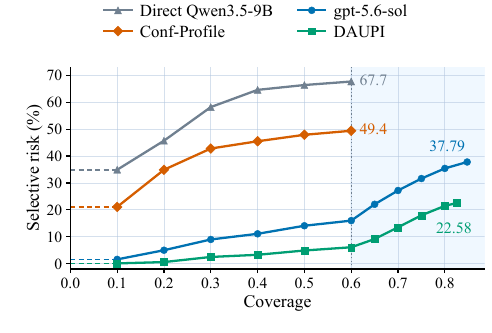}
\caption{Selective risk on the common coverage grid and at higher coverage. Dashed lines extend each system's risk at 10\% coverage back to zero coverage for integration only. The shaded region shows additional replay results for gpt-5.6-sol and DAUPI, excluded from pAURC.}
\label{fig:risk_coverage_main}
\end{figure}

\paragraph{Risk at comparable coverage}
We vary the acceptance cutoff on frozen candidate traces. DAUPI has the lowest normalized pAURC on $[0,0.6]$ at 0.026, compared with 0.083 for direct gpt-5.6-sol (Table~\ref{tab:risk_coverage}). At approximately 80\% coverage, selective risk remains lower for DAUPI (21.49\% versus 35.41\%, Figure~\ref{fig:risk_coverage_main}).

\begin{table}[t]
\centering
\setlength{\tabcolsep}{3pt}
\caption{Normalized partial AURC on $[0,0.6]$ from the six positive-coverage nodes up to 0.6 in Figure~\ref{fig:risk_coverage_main}, using a constant-risk extension on $[0,0.1]$. Lower is better.}
\label{tab:risk_coverage}
\begin{tabular*}{\columnwidth}{@{\extracolsep{\fill}}lr@{}}
\toprule
\textbf{System} & \textbf{pAURC@0.6}$\downarrow$ \\
\midrule
Direct Qwen3.5-9B & 0.535 \\
Conf-Profile & 0.379 \\
gpt-5.6-sol & 0.083 \\
\rowcolor{daupifocus}DAUPI & \textbf{0.026} \\
\bottomrule
\end{tabular*}
\end{table}

\begin{table}[t]
\centering
\setlength{\tabcolsep}{3pt}
\caption{Calibration quality on 301 support-passing candidate stages from the 30-user threshold-selection subset. Maps are fit only on the disjoint 30-user calibration-fitting subset. Lower is better. Appendix~\ref{app:calibration_details} reports fitting-scope support counts.}
\label{tab:calibration_scope_main}
\begin{tabular*}{\columnwidth}{@{\extracolsep{\fill}}lrr@{}}
\toprule
\textbf{Calibration} & \textbf{ECE}$\downarrow$ & \textbf{Brier}$\downarrow$ \\
\midrule
Raw confidence & 0.139 & 0.221 \\
Global isotonic & 0.074 & 0.198 \\
\rowcolor{daupifocus}Hierarchical isotonic & \textbf{0.051} & \textbf{0.186} \\
\bottomrule
\end{tabular*}
\end{table}

\paragraph{Calibration after verification}
Calibration maps are fit only on the 30-user calibration-fitting subset and evaluated, without refitting, on support-passing candidates from the disjoint 30-user threshold-selection subset. Hierarchical calibration reduces ECE from 0.139 to 0.051 and Brier score from 0.221 to 0.186 (Table~\ref{tab:calibration_scope_main}). On the controller-development subset, the tested controller variations change $F_{\mathrm{AC}}$ by at most 0.79 percentage points relative to the default (Appendix~\ref{app:controller_sensitivity}).

DAUPI first calibrates each candidate using a dataset--attribute--route map. If the current scope contains fewer than $n_{\mathrm{cal}}=10$ support-passing labeled candidate stages in the calibration-fitting subset, calibration falls back to dataset--attribute and then dataset--route maps. On PANDORA, 68.7\% of test-time scored candidates use the most specific map, while 24.5\% and 6.8\% use the two fallback levels, respectively. All three dataset--route maps have sufficient support, so no candidate requires a broader scope or is rejected solely due to a missing calibration map. Appendix~\ref{app:calibration_details} reports map support and usage statistics and details the source-only threshold-selection procedure.

\begin{table}[t]
\centering
\setlength{\tabcolsep}{3pt}
\caption{Conflict-verification diagnostics on held-out test traces. Rates use 146 route invocations as the denominator, except invocation frequency (1,024 test pairs) and accepted accuracy (68 accepted outputs).}
\label{tab:conflict_diagnostics}
\begin{tabularx}{\columnwidth}{@{}>{\raggedright\arraybackslash}Xr@{}}
\toprule
\textbf{Outcome} & \textbf{Count / rate} \\
\midrule
Invoked & 146 / 1,024 (14.3\%) \\
Unique non-Unknown resolution & 82 (56.2\%) \\
Returned Unknown & 64 (43.8\%) \\
Passed support gate & 74 (50.7\%) \\
Accepted after calibration & 68 (46.6\%) \\
Correct among accepted & 62 / 68 (91.2\%) \\
\bottomrule
\end{tabularx}
\end{table}

\paragraph{Conflict resolution and abstention}
Of 146 conflict-verification calls, 64 return Unknown and 82 produce a unique resolution. The support gate retains 74 of those 82 candidates, and calibration leaves 68 accepted, of which 62 are correct (Table~\ref{tab:conflict_diagnostics}). Thus 78 calls (53.4\%) yield no accepted value. Appendix~\ref{app:conflict_diagnostics} reports the failure types.

\paragraph{Evidence availability and transfer}
Restricting the same 20 PANDORA users to their first 50 comments reduces coverage from 69.64\% to 42.41\% and accepted accuracy from 75.64\% to 67.37\% over 224 labeled pairs (Appendix~\ref{app:history_access}). Abstention increases as evidence becomes scarce, but the remaining predictions also become less reliable.
To assess generalization beyond PANDORA, we conduct a frozen-source transfer evaluation on SynthPAI \citep{yukhymenko2024synthpai}.
We evaluate 100 users on the three shared attributes age, gender, and country, without target-domain retraining, recalibration, or threshold selection. As shown in Table~\ref{tab:transfer_main}, DAUPI achieves 83.45\% $F_{\mathrm{AC}}$ and 69.67\% ECR, compared with 77.94\% and
61.00\% for gpt-5.6-sol. The protocol is detailed in Appendix~\ref{app:external_transfer}.

\begin{table}[t]
\centering
\setlength{\tabcolsep}{2.5pt}
\caption{Frozen-source SynthPAI transfer on 100 users and three shared attributes. All metrics are reported as percentages.}
\label{tab:transfer_main}
\begin{tabular*}{\columnwidth}{@{\extracolsep{\fill}}lrrrr@{}}
\toprule
\textbf{Method} & \textbf{Acc.} & \textbf{Cov.} & $\boldsymbol{F_{\mathrm{AC}}}$ & \textbf{ECR} \\
\midrule
Conf-Profile & 75.00 & 60.00 & 66.67 & 45.00 \\
gpt-5.6-sol & 73.20 & 83.33 & 77.94 & 61.00 \\
\rowcolor{daupifocus}DAUPI & \textbf{85.31} & 81.67 & \textbf{83.45} & \textbf{69.67} \\
\bottomrule
\end{tabular*}
\end{table}

\subsection{Inference Cost}
\label{sec:experimental_efficiency}
Because token consumption depends on the inference policy, raw usage alone does not provide a controlled efficiency comparison. We therefore replay same-checkpoint policies under common 12k--24k per-user token ceilings. DAUPI performs best at every token ceiling (Table~\ref{tab:matched_budget_main}), with actual usage depending on continuation decisions. Appendix~\ref{app:matched_budget} details the replay protocol.

To test whether extra operations explain the gain, we also compare frozen gpt-5.6-sol policies given identical evidence and the same call budget. On 224 labeled pairs, adaptive routing and stopping yield seven more correct acceptances and six fewer errors than a fixed three-route ensemble, with 65 versus 84 calls per user (Appendix~\ref{app:fixed_policy}).

\begin{table}[t]
\centering
\setlength{\tabcolsep}{2pt}
\caption{$F_{\mathrm{AC}}$ (\%) under matched per-user token ceilings.}
\label{tab:matched_budget_main}
\begin{tabularx}{\columnwidth}{@{}>{\raggedright\arraybackslash}Xrrrr@{}}
\toprule
\textbf{Method} & \textbf{12k} & \textbf{16k} & \textbf{20k} & \textbf{24k} \\
\midrule
Confidence-Continue & 61.9 & 64.8 & 66.0 & 66.2 \\
\rowcolor{daupifocus}DAUPI & \textbf{74.8} & \textbf{77.1} & \textbf{78.4} & \textbf{78.7} \\
\bottomrule
\end{tabularx}
\end{table}

\subsection{Stability and Error Analysis}
\label{sec:stability_error}
\paragraph{Seed and Attribute Stability}
Table~\ref{tab:main} reports the primary training run (seed 2026). Across three complete training runs evaluated on the same fixed test cohort, DAUPI obtains $F_{\mathrm{AC}}=78.39\pm0.38$ and ECR $=61.46\pm0.59$ (mean $\pm$ sample SD; Table~\ref{tab:seed_main}). Seed-wise $F_{\mathrm{AC}}$ ranges from 77.99\% to 78.75\%. Matched Conf-Profile seed results are reported in Appendix~\ref{app:seed_variability}.

\begin{table}[t]
\centering
\setlength{\tabcolsep}{3pt}
\caption{DAUPI variability across complete runs. A/C is accepted/correct. $N=1{,}024$. Parentheses give sample SD.}
\label{tab:seed_main}
\begin{tabular*}{\columnwidth}{@{\extracolsep{\fill}}clrr@{}}
\toprule
\textbf{Seed} & \textbf{A/C} & $\boldsymbol{F_{\mathrm{AC}}}$ & \textbf{ECR} \\
\midrule
2026 & 800 / 635 & 78.75 & 62.01 \\
2027 & 806 / 630 & 78.44 & 61.52 \\
2028 & 785 / 623 & 77.99 & 60.84 \\
\midrule
Mean (SD) & -- & 78.39 (0.38) & 61.46 (0.59) \\
\bottomrule
\end{tabular*}
\end{table}

\paragraph{Training-stage and Pseudo-label Robustness}
Table~\ref{tab:training_stage_main} isolates the contribution of GRPO: adding GRPO to the same SFT data improves $F_{\mathrm{AC}}$ by 2.84 points and ECR by 4.39 points.

\begin{table}[t]
\centering
\setlength{\tabcolsep}{3pt}
\caption{Training-stage ablation on PANDORA (seed 2026). All metrics are reported as percentages.}
\label{tab:training_stage_main}
\begin{tabular*}{\columnwidth}{@{\extracolsep{\fill}}lrrrr@{}}
\toprule
\textbf{Training} & \textbf{Acc.} & \textbf{Cov.} & $\boldsymbol{F_{\mathrm{AC}}}$ & \textbf{ECR} \\
\midrule
SFT only & 75.84 & 75.98 & 75.91 & 57.62 \\
SFT + GRPO & \textbf{79.38} & \textbf{78.13} & \textbf{78.75} & \textbf{62.01} \\
\bottomrule
\end{tabular*}
\end{table}

We further assess sensitivity to pseudo-label generation through teacher substitution, controlled label noise, and training annotation-verification ablations (Table~\ref{tab:teacher_main}).

\begin{table}[t]
\centering
\setlength{\tabcolsep}{3pt}
\caption{Pseudo-label sensitivity on the same held-out test cohort.}
\label{tab:teacher_main}
\begin{tabularx}{\columnwidth}{@{}>{\raggedright\arraybackslash}Xr@{}}
\toprule
\textbf{Training annotation setting} & $\boldsymbol{F_{\mathrm{AC}}}$ \\
\midrule
Teacher A + verification & 78.75 \\
Teacher B + verification & 78.21 \\
Teacher A + verification + 10\% noise & 77.62 \\
Teacher A without verification & 75.94 \\
Teacher A without verification + 10\% noise & 73.80 \\
\bottomrule
\end{tabularx}
\end{table}

Teacher substitution reduces $F_{\mathrm{AC}}$ by 0.54 points, while 10\% label noise reduces it by 1.13 points. Removing training annotation verification causes larger drops of 2.81 points without noise and 3.82 points with noise, suggesting that verification is more consequential than the tested teacher substitution. Training data and annotation-intervention settings are described in Appendix~\ref{app:training_details}.

\paragraph{Controller Sensitivity}
On the controller-development subset, one-at-a-time changes to $\lambda$, $\eta$, or $B_{\max}$ yield $F_{\mathrm{AC}}$ between 77.31 and 78.10, with 4.8--5.9 mean model calls per attribute (Table~\ref{tab:controller_sensitivity}).

\paragraph{What explains the attribute scores?}
In the primary run (seed 2026), DAUPI improves
$F_{\mathrm{AC}}$ over direct gpt-5.6-sol on all 12 PANDORA attributes, with gains ranging
from 3.64 points on gender to 11.12 on Big Five extraversion
(Table~\ref{tab:per_attribute_full}).

Our manual audit found explicit ages for 70 of 72 correct
age predictions (Table~\ref{tab:self_report}).
For the 175 Big Five pairs without a self-reported score,
DAUPI correctly answered 60 of 85 accepted pairs, compared
with 61 of 104 for gpt-5.6-sol with reasoning enabled
(Table~\ref{tab:sol_reasoning}).
DAUPI achieved higher selective accuracy
(70.59\% vs.\ 58.65\%) at lower coverage
(48.57\% vs.\ 59.43\%).

\paragraph{When does another route help?}
An additional route can make an already correct value verifiable. In an MBTI example, aggregation supplied traceable support for the same candidate that failed direct verification. Conversely, conflicting ages without a resolvable timeline justified abstention (Appendix~\ref{app:decision_cases}).

To examine abstention behavior, we analyze 64 Unknown outcomes from conflict verification: unresolved same-context values (24), inseparable temporal scopes (16), negation/retraction without replacement (11), ambiguous attribution (8), and malformed or indeterminate verification (5). Most conflict-verification Unknown outcomes reflect unresolved evidential ambiguity. Appendix~\ref{app:conflict_diagnostics} details the classification procedure (Table~\ref{tab:conflict_failure_types}).

\section{Conclusion}

We formulate reliable user profiling as evidence-state-aware selective inference and propose DAUPI, which adapts candidate construction to direct, distributed, conflicting, or insufficient evidence. By combining state-guided inference routes, gain-aware continuation, and evidence-supported calibrated acceptance, DAUPI aims to retain reliable predictions while preserving Unknown for unresolved attributes.

On PANDORA, DAUPI achieves 78.75\% $F_{\mathrm{AC}}$ and 62.01\% ECR, outperforming the evaluated baselines. Controlled ablations and reliability analyses support the contributions of evidence-state diagnosis, adaptive continuation, and independent verification. Multi-seed evaluations, matched-budget comparisons, and limited frozen-source transfer to SynthPAI provide further evidence within the evaluated settings. Overall, our findings suggest that reliable user profiling requires adapting how predictions are constructed and verified, rather than relying solely on post-hoc confidence-based rejection.

\section*{Limitations}
PANDORA remains the primary benchmark, and SynthPAI transfer covers only age, gender, and country, leaving multilingual, cross-platform, and long-horizon generalization untested. The 500-user PANDORA cohort is randomly drawn from a pool of 1,000 users prioritized for reference-label coverage after excluding very short histories. This enables more
complete attribute-wise evaluation but may introduce selection bias and limit generalization to sparsely labeled users or the broader PANDORA population. The first-50-comment comparison measures reduced access within this cohort. Performance for users with naturally short histories and transfer of personality attributes remain open questions. Reported pAURC covers only the common reachable interval $[0,0.6]$; sparse labels limit per-attribute precision, and token counts exclude retrieval latency and provider overhead. Future work should test broader populations, learned route policies, and latency- or energy-matched budgets.

\section*{Ethical Considerations}
DAUPI is designed to improve the reliability of user profiling, rather than to identify individuals or apply inferred attributes in downstream applications. Our study uses the PANDORA benchmark for research-only model training and evaluation, and the synthetic SynthPAI dataset for limited cross-dataset transfer. Nevertheless, evidence-supported profiling does not imply user consent: distributed cues may reveal attributes users did not intend to disclose, while social-media self-reports may be ironic, aspirational, quoted, or outdated. We collected no private conversations and did not attempt to identify or contact users. We report aggregate results and de-identified case summaries without searchable quotations. Even correct predictions can expose sensitive information without permission. Any application would require transparent user authorization for a defined purpose and explicit limits on which attributes may be inferred.

\bibliography{reference}

\clearpage

\appendix
\section{Detailed Rules for DAUPI}
\label{app:rule_details}

This appendix provides the detailed rules supporting Section~\ref{sec:method}.
It specifies evidence diagnosis, normalization, aggregation, conflict resolution, calibration, and budgeted continuation, together with the complete inference algorithm.

\subsection{Evidence Representation and State Diagnosis}
\label{app:evidence_diagnosis}

This subsection specifies the evidence-state assignment used in Section~\ref{sec:evidence_grouping}.
Each Reddit comment is indexed as one retrieval unit.
We encode units with BGE-base-en-v1.5 \citep{xiao2024cpack} and rank them by cosine similarity to a query formed from the target attribute name and its short schema definition.
Initial retrieval returns the top $k=8$ units.
If diagnosis remains inconclusive, one expansion step adds at most four units: immediate chronological neighbors of the highest-ranked retrieved messages are considered first, followed by the next ranked unseen units, with a hard cap of 12 messages in the evidence set.
No further retrieval expansion is allowed.
Retrieval similarity determines which passages are examined. It is not treated as evidence strength or inference confidence.

For the resulting evidence set $E_{u,i}$, the diagnostic record contains
\begin{equation}
\boldsymbol{\phi}_{u,i}
=
[\delta_{u,i},\sigma_{u,i},\kappa_{u,i},\rho_{u,i}],
\label{eq:evidence_features}
\end{equation}
where $\boldsymbol{\phi}_{u,i}$ summarizes the evidence characteristics for attribute $a_i$ of user $u$.
The directness indicator $\delta_{u,i}$ records whether a value is explicitly stated or follows from an allowed deterministic conversion.
The sufficiency indicator $\sigma_{u,i}$ records whether the evidence distinguishes a candidate value from plausible alternatives.
The consistency indicator $\kappa_{u,i}$ records whether the relevant claims are compatible after accounting for negation and temporal scope.
The source-attribution indicator $\rho_{u,i}$ records whether the supporting statements are attributable to the user rather than to another person or unendorsed quoted material.

The diagnoser assigns an evidence state
\begin{equation}
\begin{aligned}
z_{u,i}\in\{&
\mathrm{DIRECT},\mathrm{DISTRIBUTED},\\
&\mathrm{CONFLICTED},\mathrm{INSUFFICIENT}\}.
\end{aligned}
\label{eq:evidence_state}
\end{equation}
Invalid diagnostic records or evidence sets with no relevant supporting claim attributable to the user are assigned INSUFFICIENT.
Otherwise, the diagnoser applies the ordered rules in Table~\ref{tab:evidence_state_rules}, and the first satisfied condition determines the state.

\begin{table}[t]
    \centering
    \small
    \caption{
    Ordered evidence-state assignment rules.
    Decisions are based on attributable claims
    and traceable supporting passages.
    }
    \label{tab:evidence_state_rules}
    \begin{tabularx}{\columnwidth}{
        @{}
        >{\raggedright\arraybackslash}p{0.32\columnwidth}
        >{\raggedright\arraybackslash}X
        @{}
    }
        \toprule
        \textbf{State} & \textbf{Assignment condition} \\
        \midrule

        CONFLICTED
        & Relevant claims contain incompatible values,
        or their compatibility remains unresolved
        because of negation or temporal scope. \\
        \addlinespace

        DIRECT
        & A unique affirmative value follows from
        an explicit statement through an allowed
        normalization, without unresolved conflict. \\
        \addlinespace

        DISTRIBUTED
        & No direct value is available, but at least
        two nonredundant evidence groups provide
        jointly interpretable cues without
        unresolved conflict. \\
        \addlinespace

        INSUFFICIENT
        & None of the preceding conditions is
        satisfied. \\
        \bottomrule
    \end{tabularx}
\end{table}

Ambiguous attribution, paraphrase dependence, and semantic conflict are assessed by the semantic diagnoser.
A malformed diagnosis or an assignment unsupported by its cited passages yields INSUFFICIENT.
By contrast, an identified conflict that remains unresolved yields CONFLICTED rather than INSUFFICIENT.
The distinction between supported, contradicted, and insufficient evidence follows the evidence-verification perspective of FEVER \citep{thorne2018fever}.

\subsection{Deterministic Normalization and Temporal Eligibility}
\label{app:normalization}

Direct extraction admits only meaning-preserving conversions with a unique output.
Table~\ref{tab:normalization_rules} specifies the normalization rules.
A numerical value is interpreted together with its attribute and stated scale, rather than as an unqualified number.

\begin{table}[t]
    \centering
    \small
    \caption{
    Deterministic normalization rules.
    Binary MBTI codes follow the corresponding
    PANDORA attributes.
    Unlisted semantic conversions are not treated
    as direct extraction.
    }
    \label{tab:normalization_rules}
    \begin{tabularx}{\columnwidth}{
        @{}
        >{\raggedright\arraybackslash}p{0.31\columnwidth}
        >{\raggedright\arraybackslash}X
        @{}
    }
        \toprule
        \textbf{Input or attribute}
        & \textbf{Normalization rule} \\
        \midrule

        Numeric age
        & Preserve the stated number in years.
        Do not update it using the current date. \\
        \addlinespace

        MBTI introversion
        & $I\mapsto 1$; $E\mapsto 0$. \\

        MBTI intuition
        & $N\mapsto 1$; $S\mapsto 0$. \\

        MBTI thinking
        & $T\mapsto 1$; $F\mapsto 0$. \\

        MBTI perceiving
        & $P\mapsto 1$; $J\mapsto 0$. \\
        \addlinespace

        Categorical value
        & Use the released schema label or an
        explicitly enumerated alias. \\
        \addlinespace

        Age-band label
        & Preserve an explicitly stated admissible
        band. Do not introduce numeric cutoffs
        absent from the schema. \\
        \bottomrule
    \end{tabularx}
\end{table}

For numerical personality attributes, an explicit score supports direct extraction only when its meaning and scale are compatible with the target
schema.
Any conversion between scales must satisfy the same requirement of an explicitly defined, meaning-preserving mapping with a unique output.
An ambiguous scale does not establish a valid direct conversion.

Temporal eligibility is evaluated relative to the context requested by the benchmark, rather than the date on which the model is run.
When the benchmark supplies a reference time, an explicitly dated claim must be compatible with that time.
Otherwise, DAUPI preserves the temporal scope stated in the history.

A past-only statement is insufficient for an attribute explicitly asking for a current value.
No universal expiration window is imposed across attributes.
When relevant statements conflict, normalization alone cannot select a value. The opposing claims must be resolved under the rules in Appendix~\ref{app:conflict_verification}.

\subsection{Aggregation Settings}
\label{app:aggregation_details}

\paragraph{Sampling and Voting}
We sample $K=3$ proposals, keeping the evidence, prompt, and output schema fixed.
Each non-Unknown proposal receives a voting weight equal to its reported confidence in $[0,1]$.
An Unknown proposal receives weight one.
Malformed outputs, out-of-schema values, and invalid confidence scores are treated as failed proposals.
Each failed proposal contributes an Unknown vote with weight one and is not resampled.
These settings are fixed across aggregation calls.

Voting follows Equation~\ref{eq:evidence_aggregation}, and aggregate confidence is the winning vote share.
Including Unknown votes ensures that abstaining or failed samples are not excluded when computing agreement.

\paragraph{Nonredundant Evidence Groups}
An evidence group contains passages expressing the same underlying statement or describing the same event relevant to the target attribute.
Repeated quotations, overlapping excerpts, and paraphrases of the same statement belong to one group, even when they occur in different messages.

Passages form separate groups when they contribute distinct relevant facts or describe separate events, rather than restating the same information.
The grouping considers the attributed speaker, the statement or event being described, and any explicit temporal references.
Acceptance of a non-Unknown aggregate requires support from at least two nonredundant evidence groups.
Two passages count toward this requirement as separate groups only when the available context establishes that they provide distinct relevant information.
Each group retains the identifiers of its source messages and the supporting text spans.

\paragraph{Abstention Conditions}
The aggregate is Unknown if fewer than two proposals are valid, the highest voting score is tied, or a winning non-Unknown value is proposed by fewer than two samples.
A zero total voting weight produces Unknown.
Passing these aggregation checks does not by itself establish final acceptance, which additionally requires the evidence-support and calibrated-confidence conditions defined in the main text.

\subsection{Conflict Verification Rules}
\label{app:conflict_verification}

Conflict verification examines supporting and opposing claims in their original contexts.
The following rules specify when opposing evidence can be resolved and when the route must retain Unknown.

A claim is represented internally by its subject, proposed value, polarity, temporal scope, and source span.
Claims about another person, hypothetical situations, and unendorsed quotations cannot establish a value for the user.
A negated value excludes that value but does not establish an alternative.
An explicit correction can supersede the statement it corrects.
For a time-dependent attribute, an explicitly supported transition can distinguish an earlier state from the state applicable to the requested reference context.
A later message position or timestamp alone does not resolve a contradiction about the same temporal context.

Let $\mathcal{S}_{u,i}(v)$ contain the affirmative claims supporting value $v$ in the target context, and let $\mathcal{O}_{u,i}(v)$ contain the relevant claims opposing it.
Define
$\mathrm{Resolved}(e,v)=1$
only when the verifier cites a rule-supported reason that opposing claim $e$ does not invalidate $v$, such as different subject attribution, different temporal scope, or an explicit correction.
The verified admissible set is
\begin{equation}
\begin{aligned}
\mathcal{A}_{u,i}
=
\bigl\{
v\in\mathcal{V}_i:\;&
\mathcal{S}_{u,i}(v)\neq\varnothing,\\
&
\mathrm{Resolved}(e,v)=1\\
&
\text{for every }e\in\mathcal{O}_{u,i}(v)
\bigr\}.
\end{aligned}
\label{eq:conflict_resolution}
\end{equation}
The route returns a value only when $\mathcal{A}_{u,i}$ contains exactly one admissible outcome.
An explicit retraction without a supported replacement therefore yields Unknown.

\subsection{Hierarchical Calibration and Finite Threshold Selection}
\label{app:calibration_details}

The 100-user validation split is partitioned at user level into controller-development (40 users), calibration-fitting (30 users), and threshold-selection (30 users) subsets. The three subsets are disjoint, and none overlaps the 100-user test split.

\paragraph{Calibration Hierarchy and Minimum Support}
Calibration first uses the dataset--attribute--route scope and falls back to dataset--attribute, dataset--route, dataset, route, and global scopes. A scope is eligible only when it contains at least $n_{\mathrm{cal}}=10$ support-passing labeled candidate stages in the calibration-fitting subset. This minimum-support rule prevents an isotonic map from being fit to a handful of examples. PANDORA test candidates therefore stop at the first eligible PANDORA-specific scope. Route-level and global calibration maps fitted on the source dataset are retained for transfer to unseen datasets. If no eligible map exists, the candidate is not accepted.

\paragraph{Finite Threshold Candidates}
Let $\mathcal{H}$ denote the eligible calibration scopes, and let $\mathcal{J}^{\mathrm{sel}}_h$ contain support-passing candidate stages assigned to scope $h$ on the disjoint threshold-selection subset. The threshold candidates are
\begin{equation}
\mathcal{T}_h=\left\{\mathrm{con}_{u,i}^{(t)}:(u,i,t)\in\mathcal{J}^{\mathrm{sel}}_h\right\}\cup\{+\infty\}.
\label{eq:threshold_candidates}
\end{equation}
The sentinel $+\infty$ rejects every candidate assigned to that scope.

\paragraph{Trace Replay and Threshold Selection}
For the active PANDORA hierarchy, a threshold vector $\boldsymbol{\tau}=(\tau_h)_{h\in\mathcal{H}}$ is selected by replaying candidates in their original execution order and retaining the first stage satisfying Equation~\ref{eq:joint_acceptance}. Threshold selection maximizes $F_{\mathrm{AC}}$ on the threshold-selection subset only. Dataset-specific thresholds start at $+\infty$ and are updated coordinatewise over the finite sets $\mathcal{T}_h$. Ties are resolved by higher selective accuracy and then by the larger threshold. The resulting solution is coordinatewise rather than globally optimal and is frozen before test evaluation.

For transfer to an unseen dataset, thresholds for dataset-agnostic route and global scopes are also learned from PANDORA only. Each such scope is selected independently on the same threshold-selection users by counterfactually assigning every support-passing PANDORA candidate stage eligible for that scope to the route/global map, preserving its original stage order and support decision. This produces finite source-only thresholds even when a finer PANDORA-specific scope would have been used in the active source hierarchy. At SynthPAI evaluation, all PANDORA-specific scopes are skipped by construction. The candidate uses its route map and corresponding source-selected route threshold, with the global map/threshold as fallback. No SynthPAI labels, scores, or operating points enter calibration or threshold selection.

\paragraph{Independent Calibration Evaluation}
All isotonic maps are fit only on the 30-user calibration-fitting subset. Calibration quality is then measured on 301 support-passing candidate stages from the disjoint 30-user threshold-selection subset, before acceptance-threshold optimization. Thus, the ECE and Brier values in Table~\ref{tab:calibration_scope_main} are out-of-fit-sample with respect to the isotonic maps. The subsequent threshold search uses the same threshold-selection users but does not refit those maps. ECE uses 10 equal-width confidence bins, and Brier score is the mean squared error between calibrated confidence and the binary correctness indicator defined in Appendix~\ref{app:scoring_protocol}.

\paragraph{Fitting-scope Support and Test-time Backoff}
Table~\ref{tab:calibration_fit_support} reports the support available when fitting the hierarchy. Counts at broader levels reuse the same candidate stages and are therefore not additive. Because the calibration-fitting data come from one source dataset, dataset--route and route have identical support here. Both levels are retained in the hierarchy so dataset-agnostic route maps remain available under cross-dataset transfer. The hierarchy also records which fitted scope supplies each test-time score and whether a candidate is rejected because no map is available. Table~\ref{tab:calibration_scope_usage_app} reports test-time usage shares.

\begin{table}[t]
\centering
\small
\setlength{\tabcolsep}{3pt}
\caption{Support for isotonic calibration maps on the 30-user calibration-fitting subset. A map is eligible only for $n\ge10$. For scopes with multiple eligible maps, support is reported as median [min, max]. Broader scopes reuse stages and counts are not additive.}
\label{tab:calibration_fit_support}
\begin{tabularx}{\columnwidth}{@{}>{\raggedright\arraybackslash}Xrr@{}}
\toprule
\textbf{Scope} & \textbf{Eligible / total} & \textbf{Support per eligible map} \\
\midrule
Dataset--attribute--route & 20 / 36 & 13 [10, 22] \\
Dataset--attribute & 9 / 12 & 28 [21, 38] \\
Dataset--route & 3 / 3 & 96 [85, 107] \\
Dataset & 1 / 1 & 288 \\
Route & 3 / 3 & 96 [85, 107] \\
Global & 1 / 1 & 288 \\
\bottomrule
\end{tabularx}
\end{table}

\begin{table}[t]
\centering
\small
\caption{Calibration-scope usage for PANDORA test-time scored candidate stages.}
\label{tab:calibration_scope_usage_app}
\begin{tabular*}{\columnwidth}{@{\extracolsep{\fill}}lr@{}}
\toprule
\textbf{Scope used} & \textbf{Share (\%)} \\
\midrule
Dataset--attribute--route & 68.7 \\
Dataset--attribute & 24.5 \\
Dataset--route & 6.8 \\
Dataset & 0.0 \\
Route/global & 0.0 \\
No map / rejection & 0.0 \\
\bottomrule
\end{tabular*}
\end{table}

\subsection{Gain Estimation and Budgeted Inference}
\label{app:decision_details}
\label{app:gain_details}

This subsection specifies the gain estimator and budget rules used for continuation.
Algorithm~\ref{alg:daupi_inference} combines these rules with evidence grouping and joint acceptance.

\paragraph{Gain Estimation with Minimum-support Backoff}
Gain estimation uses only the 40-user controller-development subset. For each applicable continuation, the loss is zero when the resulting candidate passes the evidence-support gate and matches the reference, and one otherwise. Let $\Delta_j$ denote the loss before a continuation minus the loss after it.

The full gain bucket is $b_0(H)=(z,\mathrm{retrieval\text{-}exhausted},r_{\mathrm{prev}},v)$, where $z$ is evidence state and $v$ is the latest verification outcome. Sparse buckets back off deterministically as $b_1(H)=(z,r_{\mathrm{prev}},v)$, $b_2(H)=(z,r_{\mathrm{prev}})$, and $b_3(H)=(z)$. For candidate next route $r$, let $N_\ell(H,r)$ denote the number of controller-development traces matching $b_\ell(H)$ and route $r$. The controller uses the first level with at least $n_{\mathrm{gain}}=8$ traces:
\begin{equation}
\begin{aligned}
N_\ell(H,r)
&=\left|\mathcal{J}_{b_\ell(H),r}\right|,\\
\ell^\star
&=\min\{\ell:N_\ell(H,r)\ge n_{\mathrm{gain}}\},\\
\widehat{G}(r\mid H)
&=\frac{1}{N_{\ell^\star}(H,r)}
  \sum_{j\in\mathcal{J}_{b_{\ell^\star}(H),r}}\Delta_j.
\end{aligned}
\label{eq:estimated_gain}
\end{equation}
If no bucket reaches the minimum support, the estimate backs off to the route-level mean. If the route itself is unseen, the gain is set to zero. Negative means are retained. At inference time, reference labels and confidence scores are never inputs to $\widehat{G}$.

The full state features distinguish no candidate, traceability failure, semantic-support failure, route-condition failure, and a passed gate. In the controller-development traces, the full buckets contain a median of 18 observations (interquartile range [11, 31]). 14.6\% of continuation decisions require at least one backoff level and 2.1\% reach the route-level prior.

\paragraph{Route Availability and Budget}
Let $\mathcal{U}$ contain the inference routes, $\mathcal{A}(H)$ the routes already executed, and $\chi_r(H)\in\{0,1\}$ indicate whether route $r$ is applicable to the available evidence.
Let $d(r)$ denote its position in the order direct extraction, aggregation, and conflict verification.
The largest executed position is $d_{\max}(H)$, with $d_{\max}(H)=0$ before any route is executed.

Given the remaining budget $B_{u,i}^{(t)}$, the feasible route set is
\begin{equation}
\begin{aligned}
\mathcal{Q}(H)=\bigl\{
r\in\mathcal{U}\setminus\mathcal{A}(H):\;&
\chi_r(H)=1,\\
&d(r)>d_{\max}(H),\\
&C(r)\leq B_{u,i}^{(t)}
\bigr\}.
\end{aligned}
\label{eq:available_routes}
\end{equation}

The reserved route cost counts model calls after evidence diagnosis: $C(r)=2$ for direct extraction (one extraction call plus one independent support-verification call), $C(r)=4$ for aggregation (three proposal calls plus one support-verification call), and $C(r)=2$ for conflict verification (one conflict-resolution call plus one support-verification call). Semantic retrieval itself is local embedding computation and does not consume the model-call budget. The diagnosis call is counted separately from $C(r)$ and is included in the overall per-attribute model-call budget.

\paragraph{Controller Settings}
The controller uses a maximum budget of $B_{\max}=10$ model calls per requested attribute. Diagnosis, candidate generation, verification, repair, and retry calls consume the same budget. The cost penalty is $\lambda=0.06$, and the minimum required net gain is $\eta=0.02$.
An additional route is executed only when its estimated gain exceeds its call-cost penalty by more than $\eta$ and its reserved cost fits
the remaining budget. These values are chosen on the controller-development subset only. Appendix~\ref{app:controller_sensitivity} reports one-at-a-time sensitivity to $\lambda$, $\eta$, and $B_{\max}$.

\paragraph{Inference Procedure}
Algorithm~\ref{alg:daupi_inference} summarizes the DAUPI inference procedure, combining evidence grouping, route execution, joint acceptance, and budgeted continuation.

In the algorithm, $\operatorname{GroupEvidence}$ selects relevant passages, diagnoses their evidence state, and performs at most one bounded context expansion when needed. It returns the evidence set $E$, diagnosed
state $z$, retrieval-exhaustion indicator $e$, and model-call usage $b$.
$\operatorname{ExecuteAndCheck}$ executes the selected route and checks the supporting evidence for the resulting candidate within the remaining budget.
Both operations return their call usage. The initial remaining budget is $B_{\max}-b$ after evidence grouping. Execution checks found no user--attribute pair exceeding its configured limit.
$\operatorname{Update}$ updates the controller state with the evidence, executed routes, verification outcomes, and remaining budget.
Candidate acceptance follows Equation~\ref{eq:joint_acceptance}.

\begingroup
\refstepcounter{algorithm}
\label{alg:daupi_inference}
\noindent
\textbf{Algorithm~\thealgorithm}
Difficulty-adaptive user profile inference
\par\nobreak

\begin{algorithmic}[1]
\Require User history $D_u$, target attributes $A_u$
\Ensure User profile $P_u$

\For{each $a_i\in A_u$}
    \State $\tilde{y}_{u,i}\gets\mathrm{Unknown}$
    \State $t\gets0$, $\mathcal{A}\gets\emptyset$

    \State $(E,z,e,b)\gets$
    \Statex \hspace{\algorithmicindent}
        $\operatorname{GroupEvidence}(D_u,a_i,B_{\max})$
    \State $B\gets B_{\max}-b$

    \If{diagnosis fails or $z=\mathrm{INSUFFICIENT}$}
        \State Record stopping reason and call usage
        \State \textbf{continue}
    \EndIf

    \State $r\gets$ initial route determined by $z$

    \While{$r\neq\emptyset$ and $C(r)\leq B$}
        \State Reserve $C(r)$ calls
        \State $(c,b)\gets$
        \Statex \hspace{\algorithmicindent}
            $\operatorname{ExecuteAndCheck}(r,E,B)$
        \State Release unused reserved calls
        \State $B\gets B-b$, $t\gets t+1$
        \State $\mathcal{A}\gets\mathcal{A}\cup\{r\}$

        \If{$\mathrm{Accept}(c)=1$}
            \State $\tilde{y}_{u,i}\gets\hat{y}(c)$
            \State \textbf{break}
        \EndIf

        \State $H\gets
            \operatorname{Update}(E,z,e,c,\mathcal{A},B)$

        \If{$\mathcal{Q}(H)=\emptyset$}
            \State \textbf{break}
        \EndIf

        \State Select $r^{*}$ using
            Equation~\ref{eq:next_route}

        \If{$\widehat{G}(r^{*}\mid H)
            -\lambda C(r^{*})\leq\eta$}
            \State \textbf{break}
        \EndIf

        \State $r\gets r^{*}$
    \EndWhile

    \State Record stopping reason and call usage
\EndFor

\State $P_u\gets
    \{(a_i,\tilde{y}_{u,i})\mid a_i\in A_u\}$
\State \Return $P_u$
\end{algorithmic}
\endgroup

\section{Additional Experimental Details}
\label{app:experimental_details}

This appendix details the training and deployment of DAUPI.
It describes the training data and SFT, the GRPO objectives and sample selection, and the optimization settings and inference configuration.

\subsection{Training Data and SFT}
\label{app:training_details}

DAUPI uses SFT followed by GRPO.
Training draws exclusively on the 300-user PANDORA training split. All 100 validation users and 100 test users are excluded from training-data construction and label-vocabulary extraction. Training reference labels define admissible values but are not used as per-user supervision targets. Records are checked for user identity and source-history consistency.

\paragraph{Supervision Targets}
The annotation pool contains 3,600 requested user--attribute tasks from 300 users and 12 attributes before filtering. After generation and verification, 3,184 examples are retained for SFT: 2,231 accepted-value targets and 953 Unknown targets. The remaining 416 are removed because of API failure (109), malformed or out-of-schema output (142), or failed quotation-span verification (165). Accepted targets require a passing verification flag and evidence quotations matching contiguous input spans.

Targets contain a value, confidence in $[0,1]$, verbatim evidence, and an acceptance or insufficiency decision.
These annotations supervise output generation. The trained Qwen performs inference within the DAUPI framework described in Section~\ref{sec:method}.

\paragraph{Pseudo-label Generation and Teacher Audit}
The annotation procedure uses direct extraction, evidence recovery, and three-sample aggregation with embedded verification. Teacher A (gpt-5.6-sol) and a fixed prompt schema are used throughout the primary pseudo-label construction. Teacher B (Qwen3.6-Plus) serves as the alternative pseudo-label generator in the teacher-substitution control. The annotation configuration uses threshold zero, an identity confidence mapping, and zero gain--cost weight. These settings concern pseudo-label generation, not test-time calibration or continuation.

To assess circularity and teacher bias, we manually audit a stratified sample of 300 training pseudo-labels without exposing annotators to the teacher confidence. The audit yields 92.0\% value agreement, 96.3\% quotation-span validity, and 89.7\% agreement on accept-versus-Unknown decisions.

For the teacher-substitution and annotation-verification controls, the training-user tasks and optimization budget are held fixed. The 10\% label-noise variants perturb only admissible training targets and do not use test labels.

\subsection{GRPO Objectives and Sample Selection}
\label{app:grpo_details}

During GRPO training, sampled responses are evaluated against fixed pseudo-label targets.
Benchmark reference labels are not used as correctness targets.
GRPO uses accepted pseudo-labels with confidence in $[0.25,0.75]$. Unknown targets are used in SFT only.

For a generated response $(\hat{y},\hat{d},\hat{p})$, $\hat{y}$ denotes the inferred value, $\hat{d}$ the decision, and $\hat{p}\in[0,1]$ the reported confidence.
The corresponding fixed targets are $(y^{\mathrm{T}},d^{\mathrm{T}},p^{\mathrm{T}})$, where the superscript $\mathrm{T}$ identifies the pseudo-label target.
Let $v\in\{0,1\}$ indicate whether the response contains valid required fields and its evidence quotations match contiguous spans in the visible input.
Let $m\in\{0,1\}$ indicate whether both the generated value and decision match their targets.
The reward is
\begin{equation}
R_{\mathrm{DAUPI}}
=
\begin{cases}
-2, & v=0,\\
-1, & v=1,\ m=0,\\
2-|\hat{p}-p^{\mathrm{T}}|, & v=1,\ m=1.
\end{cases}
\label{eq:daupi_training_reward}
\end{equation}

Quotation matching checks textual occurrence rather than semantic entailment.
The reward encourages agreement with fixed annotations.

\subsection{Optimization Settings and Deployment}
\label{app:training_configuration}

GRPO is initialized from the SFT adapter, with a frozen copy used as the reference policy.

\paragraph{Optimization}
LoRA uses rank 16, scaling factor 32, and dropout 0.05 on the text-model linear layers.
SFT runs for two epochs at learning rate $10^{-5}$; GRPO runs for 45 optimization steps at $10^{-6}$.
The per-device batch size is one, with gradient accumulation of 32 and 128 steps for SFT and GRPO, respectively.

Both stages use AdamW, zero weight decay, warmup ratio 0.03, BF16 precision, non-reentrant gradient checkpointing, and no sequence packing. Seed 2026 is the primary run. Complete training is repeated with seeds 2027 and 2028. The run seed controls Python, NumPy, PyTorch CPU/CUDA RNGs, dataloader order, LoRA initialization, and GRPO rollout sampling. The 500-user cohort, train/validation/test split, pseudo-label pool, retrieval index, and validation subpartitions are held fixed across the three training seeds.
GRPO uses eight generations per prompt, temperature 1.0, top-$p$ 0.95,
group-normalized rewards, KL coefficient 0.001, and generation batch size eight.
DAUPI uses the 9B-parameter Qwen3.5-9B.
Each complete SFT+GRPO training run was conducted
using four NVIDIA H100 GPUs (80 GB each), requiring
approximately 40 hours (16 hours for SFT and 24 hours
for GRPO).

\paragraph{Training Sequence-Length Limits}
During SFT and GRPO, each training example is limited to 8,192 tokens, with up to 7,168 prompt tokens and 1,024 completion tokens.
Overlength inputs retain the instructions, schema, and a deterministic history prefix.
For both SFT and GRPO, examples are excluded if truncation removes required evidence quotations.
SFT examples are additionally excluded if their targets exceed the completion limit.
Targets are not truncated.

\subsection{Development-Only Threshold Motivation}
\label{app:threshold_tradeoff}
The motivating confidence-threshold sweep is computed only on the 40 controller-development users, which contain 414 released user--attribute labels after the cohort rules below. It is not used as a test result. Table~\ref{tab:threshold_tradeoff} reports exact accepted/error counts so coverage and selective risk can be reproduced directly. Raising the terminal threshold reduces coverage sharply while accepted risk remains substantial, motivating evidence-adaptive candidate construction rather than confidence filtering alone.

\begin{table}[t]
\centering\small
\caption{Fixed-threshold reproduction on 414 controller-development labels. $A$ and $E$ are accepted predictions and accepted errors. $C=A/414$ and $R=E/A$ (\%).}
\label{tab:threshold_tradeoff}
\begin{tabular*}{\columnwidth}{@{\extracolsep{\fill}}crrrr@{}}
\toprule $\tau$ & $A$ & $E$ & $C\uparrow$ & $R\downarrow$ \\
\midrule
0.1 & 185 & 98 & 44.7 & 53.0 \\
0.2 & 171 & 86 & 41.3 & 50.3 \\
0.3 & 119 & 51 & 28.7 & 42.9 \\
0.4 & 80 & 30 & 19.3 & 37.5 \\
0.5 & 75 & 27 & 18.1 & 36.0 \\
0.6 & 24 & 7 & 5.8 & 29.2 \\
0.7 & 0 & 0 & 0.0 & -- \\
\bottomrule
\end{tabular*}
\end{table}

\subsection{Split Construction, Scoring, and Baseline Parity}
\label{app:split_protocol}
\label{app:baseline_parity}

\paragraph{User Eligibility and Split Construction}
A PANDORA user is eligible when (i) at least 200 non-empty English comments remain after preprocessing, and (ii) at least one of the 12 target labels is released: age, gender, country, four MBTI dimensions, or five Big Five traits. We remove the exact flair/comment span used by PANDORA to create a released reference label when that source span is identifiable, preventing a label-construction span from being copied verbatim into the evaluation history. Other independent self-reports remain part of the history. Complete four-character MBTI types are expanded into all four dichotomies; incomplete MBTI records are discarded as a block. Likewise, a Big Five record is retained only when all five normalized trait scores are available, so within a split the four MBTI dimensions have equal denominators and the five Big Five traits have equal denominators.

Although PANDORA contains over 10,000 users \citep{gjurkovic2021pandora}, many lack reference labels for several of the 12 target attributes. In our inspection, very short histories often contained emojis or brief comments with little information about the target attributes. This motivated the minimum history length. Among eligible users we prioritize label coverage. This enables more comprehensive multi-attribute evaluation rather than selecting users based on model performance.

After applying the eligibility criteria, we retain the 1,000 users with the highest reference-label coverage and randomly sample 500 (RNG seed 2026). Iterative multi-label stratification produces user-disjoint training (300), validation (100), and test (100) splits. Validation users are further divided into controller-development (40), calibration-fitting (30), and threshold-selection (30) subsets. However, this label-coverage-enriched cohort may differ from the broader PANDORA population in attribute distributions and evidence availability, limiting the generalizability of our findings.

Table~\ref{tab:split_overlap} counts users with each label block. In the test split, 70 of the 100 users have both complete blocks. We request all 12 attributes for each test user and score only released labels. The 95 age, 98 gender and 88 country labels give 281 demographic items. The 92 complete MBTI records contribute $92\times4=368$ items and the 75 Big Five records contribute $75\times5=375$, for 1,024 of 1,200 requests.

\begin{table}[t]
\centering
\small
\setlength{\tabcolsep}{1.6pt}
\caption{PANDORA users with released labels. $U$ gives the split size. $G$ and $C$ denote gender and country, $M$ and $F$ complete MBTI and Big Five records. The last column counts users with both blocks.}
\label{tab:split_overlap}
\begin{tabular*}{\columnwidth}{@{\extracolsep{\fill}}lrrrrrrr@{}}
\toprule
Split & $U$ & Age & $G$ & $C$ & $M$ & $F$ & Both\\
\midrule
Training & 300 & 285 & 294 & 264 & 276 & 225 & 210\\
Controller & 40 & 40 & 40 & 36 & 37 & 30 & 28\\
Calibration & 30 & 29 & 29 & 26 & 28 & 23 & 22\\
Threshold & 30 & 29 & 29 & 26 & 28 & 23 & 22\\
Test & 100 & 95 & 98 & 88 & 92 & 75 & 70\\
\bottomrule
\end{tabular*}
\end{table}

\paragraph{Benchmark Matching and Correctness}
\label{app:scoring_protocol}

All correctness decisions are deterministic and fixed before model evaluation. Gender, country, and the four MBTI dimensions are correct only after an exact match to the released schema label following case normalization and the aliases in Table~\ref{tab:normalization_rules}. Age predictions are parsed as integer years and must exactly match the released PANDORA age label, and no $\pm1$-year tolerance is used. PANDORA Big Five labels are percentile scores on a 0--100 scale \citep{gjurkovic2021pandora}. We first require the prediction to identify the same trait and scale, then count it as correct when $|\hat y-y|\leq10$ percentile points. Values outside $[0,100]$, ambiguous scales, or qualitative descriptions without an explicit deterministic mapping are invalid rather than clipped. The 10-point tolerance is shared by all five traits and is not tuned per attribute or on the test set. Unknown is never counted as correct, and it affects coverage through the common selective-evaluation definitions in Section~\ref{sec:experiments}.

\paragraph{Categorical Micro-$F_1$}
We pool the 554 gender, country and MBTI items, treating each attribute--value combination as a distinct class. A correct acceptance contributes one true positive, an incorrect acceptance contributes one false positive and one false negative, and an abstention contributes one false negative. For $A$ accepted and $C$ correct items, micro-$F_1=2C/(554+A)$. The counts from Table~\ref{tab:per_attribute_full} give $358$ correct out of $445$ accepted for DAUPI and $304$ out of $462$ for direct gpt-5.6-sol. Age and Big Five retain their numeric scoring rules.

\paragraph{Conf-Profile Reproduction versus Matched Confidence Control}
The Conf-Profile row in Table~\ref{tab:main} is a training-based reproduction on PANDORA. It retains the method's confidence-hinted pseudo-label synthesis, $M=10$ parallel samples, confidence-weighted voting, five-bin confidence calibration, SFT, and confidence-guided GRPO, while using the same 300 PANDORA training users and the Qwen3.5-9B as our controlled comparison. Its internal calibrated confidence remains part of training. For a comparable selective operating point, its final predictions also pass through the common 30-user evaluation-time calibration and 30-user threshold-selection protocol used for all systems.

By contrast, Matched CONF in Table~\ref{tab:controlled_analysis} is not Conf-Profile. It is an inference-only control on the trained DAUPI checkpoint: it uses the same target-aware retrieval and support verifier but removes evidence-state routing and the gain controller, repeatedly applying $K=3$ confidence-weighted aggregation rounds until the common call budget is exhausted or a calibrated candidate is accepted. Confidence-Continue shares DAUPI's diagnosed initial route and fixed route order but replaces $\widehat G-\lambda C$ with a single controller-development threshold: after a failed acceptance, it continues when the current support-passing candidate has calibrated confidence below $\theta_{\mathrm{cont}}=0.70$ (or when no support-passing candidate exists), subject to applicability and budget. Keyword Only is a retrieval ablation: the semantic retriever is replaced by a case-insensitive lexical score over the attribute name and predefined schema aliases, with ties broken by recency; top-8 retrieval, one bounded expansion, and all downstream DAUPI modules remain unchanged. No State Diagnosis disables evidence-state diagnosis and replaces state-guided initialization with a configured fixed initial action sequence. No Independent Verification removes the separate inference-time evidence-verification stage.

\paragraph{Matched Abstention Protocol}
All direct baselines emit the same JSON fields for candidate value, Unknown, evidence spans, and scalar confidence. The same normalization and invalid-output rules are applied after generation. Each model's confidence is calibrated using only the 30-user calibration-fitting subset, and its threshold is chosen only on the 30-user threshold-selection subset. Policy-control hyperparameters (including $\theta_{\mathrm{cont}}$) are chosen only on controller-development users.

\paragraph{History Inputs}
The 200-comment minimum determines eligibility. For the baselines, we retain comments in their original order up to a shared input-token budget. The number retained therefore depends on comment length. The per-user totals in Appendix~\ref{app:matched_budget} include both inputs and outputs across calls.

\paragraph{Implementation Details Required for Reproducibility}
\label{app:implementation_details}

DAUPI's diagnoser, direct extractor, aggregator, conflict verifier, and support verifier all use the seed-specific final Qwen3.5-9B SFT+GRPO checkpoint, with the trained adapter merged for inference. Independent verification is a separate model call with a verifier-specific prompt that receives the candidate and quoted evidence but not the generator's confidence or rationale. Diagnosis, direct extraction, conflict verification, and support verification use greedy decoding (temperature 0, top-$p$ 1.0) with a 512-token completion cap. Aggregation uses $K=3$ independent samples with temperature 0.7, top-$p$ 0.95, and the same completion cap.

For the direct API baselines in Table~\ref{tab:main},
we request non-thinking modes through provider-specific
settings. For example, our OpenAI calls set
\textit{reasoning\_effort} to \textit{none}.
We report a separate gpt-5.6-sol Direct run with
reasoning enabled in Appendix~\ref{app:sol_reasoning}. Pseudo-label generation uses temperature 0.2, top-$p$ 0.95, and a 1,024-token completion cap. The same normalization, support-verification wrapper, invalid-output handling, and abstention protocol are applied after generation.

\paragraph{Fixed Route Prompts}
Table~\ref{tab:fixed_route_prompts} presents the prompt bodies used verbatim apart from substituting the bracketed fields. All model outputs must be valid JSON. An unparsable output is treated as failed/Unknown.

\subsection{Evidence-State Diagnosis Robustness}
\label{app:diagnosis_robustness}

Two annotators independently label 240 validation user--attribute cases into DIRECT, DISTRIBUTED, CONFLICTED, and INSUFFICIENT using only the rules in Table~\ref{tab:evidence_state_rules}. The rules in Table~\ref{tab:evidence_state_rules} constitute the complete annotation instructions; no additional annotation guidelines were provided. Inter-annotator agreement, measured by Cohen's $\kappa$, is 0.81. Disagreements are adjudicated to form the evaluation gold set. Controlled perturbations apply meaning-preserving paraphrases, irrelevant-message insertion, and ambiguous-speaker distractors to the same cases. Table~\ref{tab:diagnosis_main} summarizes the diagnosis robustness results. The dominant confusion is DISTRIBUTED versus INSUFFICIENT, while CONFLICTED is comparatively stable. The false-DIRECT rate among non-DIRECT gold cases is 3.1\%.

\subsection{Conflict-Verification Diagnostics}
\label{app:conflict_diagnostics}

Among the 64 Unknown outcomes from conflict verification (Table~\ref{tab:conflict_diagnostics}), each is assigned to the first applicable failure category under the rules in Appendix~\ref{app:conflict_verification}. Table~\ref{tab:conflict_failure_types} reports the mutually exclusive categories. Of these outcomes, 40 (62.5\%) involve unresolved same-context values or inseparable temporal scopes, indicating that evidential ambiguity dominates verification-format failures.

\begin{table}[t]
\centering
\small
\setlength{\tabcolsep}{3pt}
\caption{Resolution-failure types among conflict-verification outputs that remain Unknown. Percentages are relative to the 64 Unknown route outcomes.}
\label{tab:conflict_failure_types}
\begin{tabular*}{\columnwidth}{@{\extracolsep{\fill}}lr@{}}
\toprule
\textbf{Resolution-failure type} & \textbf{Count (\%)} \\
\midrule
Same-context values, no correction & 24 (37.5) \\
Temporal scopes not separable & 16 (25.0) \\
Negation/retraction, no replacement & 11 (17.2) \\
Ambiguous speaker/source attribution & 8 (12.5) \\
Malformed/indeterminate verification & 5 (7.8) \\
\midrule
Total & 64 (100.0) \\
\bottomrule
\end{tabular*}
\end{table}

\subsection{Controller Sensitivity}
\label{app:controller_sensitivity}

\begin{table}[t]
\centering\small
\caption{One-at-a-time controller sensitivity on the controller-development subset. Calls are mean model calls per requested attribute.}
\label{tab:controller_sensitivity}
\begin{tabular*}{\columnwidth}{@{\extracolsep{\fill}}lrr@{}}
\toprule
\textbf{Setting} & $\boldsymbol{F_{\mathrm{AC}}}$ & \textbf{Calls} \\
\midrule
$\lambda=0.03$ & 77.92 & 5.9 \\
$\lambda=0.06$ (default) & 78.10 & 5.4 \\
$\lambda=0.09$ & 77.64 & 5.0 \\
$\eta=0.00$ & 77.95 & 5.7 \\
$\eta=0.04$ & 77.70 & 5.1 \\
$B_{\max}=8$ & 77.31 & 4.8 \\
$B_{\max}=12$ & 78.05 & 5.7 \\
\bottomrule
\end{tabular*}
\end{table}

Table~\ref{tab:controller_sensitivity} reports one-at-a-time variations of $\lambda$, $\eta$, and $B_{\max}$ on the controller-development subset, with all other settings fixed at their defaults. Increasing either $\lambda$ or $\eta$ reduces mean model calls within the tested ranges, while restricting $B_{\max}$ to 8 lowers both calls and $F_{\mathrm{AC}}$.
The default configuration achieves the highest $F_{\mathrm{AC}}$ (78.10) among the tested settings. Increasing $B_{\max}$ to 12 yields a similar $F_{\mathrm{AC}}$ (78.05) but requires more mean calls per attribute (5.7 versus 5.4).

\subsection{Risk--Coverage and Matched-Budget Evaluation}
\label{app:matched_budget}

For selective evaluation, the unit is a labeled user--attribute pair, not an individual candidate stage. We first freeze every pair's complete candidate trace, evidence-support outcomes, calibrated stage scores, and executed route order. For a scalar cutoff $q$, trace replay scans that pair's stages in their original order and accepts the first stage with a passing support gate and calibrated score at least $q$. Later stages for that pair are ignored once one is accepted. If no stage qualifies, the pair is Unknown. Coverage and risk are then computed over these one-outcome-per-pair replays. Confidence ties are swept as whole score blocks, and generation, retrieval, verification, calibration maps, and route execution are never rerun during the sweep.

Direct Qwen3.5-9B and Conf-Profile reach maximum coverages of 64.1\% and 61.2\%, respectively. The largest 0.1-grid endpoint below all four maxima is therefore 0.6. Table~\ref{tab:high_coverage} compares the two systems that reach 80\% coverage. DAUPI reaches 82.62\% coverage at 22.58\% risk and direct gpt-5.6-sol reaches 84.77\% at 37.79\% risk. A validation-selected operating point in Table~\ref{tab:main} need not coincide with the maximum coverage under a scalar cutoff.

\begin{table}[t]
\centering
\small
\setlength{\tabcolsep}{3pt}
\caption{Selective risk (\%) in Figure~\ref{fig:risk_coverage_main}. Qwen and Sol denote direct Qwen3.5-9B and gpt-5.6-sol. The first six rows give the common grid used for pAURC. Grid points need not coincide with individual threshold outcomes. Above 60\%, coverage is rounded to the nearest percentage point.}
\label{tab:high_coverage}
\begin{tabular*}{\columnwidth}{@{\extracolsep{\fill}}rrrrr@{}}
\toprule
Cov. (\%) & Qwen & Conf-Profile & Sol & DAUPI\\
\midrule
10 & 34.9 & 21.1 & 1.6 & 0.98\\
20 & 45.7 & 34.9 & 5.0 & 0.6\\
30 & 58.2 & 42.8 & 9.0 & 2.5\\
40 & 64.6 & 45.5 & 11.1 & 3.3\\
50 & 66.4 & 47.9 & 14.1 & 4.9\\
60 & 67.7 & 49.4 & 16.0 & 6.1\\
\midrule
65 & -- & -- & 22.07 & 9.16\\
70 & -- & -- & 27.20 & 13.53\\
75 & -- & -- & 31.64 & 17.97\\
80 & -- & -- & 35.41 & 21.49\\
\bottomrule
\end{tabular*}
\end{table}

The reported pAURC is computed from the six displayed risk values at coverage levels $c\in\{0.1,0.2,\ldots,0.6\}$. For integration, we hold risk constant on $[0,0.1]$ at its first grid value and interpolate linearly between consecutive nodes. For DAUPI, the risk at $c=0.1$ is $0.98\%$, so we use $0.0098$ throughout $[0,0.1]$.
Let $R_{\mathrm{grid}}(c)$ denote this piecewise-defined curve. We compute
\begin{equation}
\mathrm{pAURC}_{0.6}
=\frac{1}{0.6}\int_0^{0.6}
R_{\mathrm{grid}}(c)\,dc.
\end{equation}
This six-node approximation differs from integration over all attainable tie-block endpoints. Figure~\ref{fig:risk_coverage_main} shows the
corresponding curves, and Table~\ref{tab:risk_coverage} reports the pAURC values.

For matched-budget evaluation, we replay Confidence-Continue and DAUPI under common per-user token ceilings. If the next route exceeds
the remaining budget, replay terminates, retaining an already accepted value if available and returning Unknown otherwise. Table~\ref{tab:matched_budget_main} summarizes the resulting comparison.

Direct Qwen3.5-9B, Conf-Profile, and DAUPI consume 19,610, 14,330, and 17,820 mean input-plus-output tokens per user summed across calls, respectively, under their unconstrained recorded configurations. Retrieval CPU time and hardware-specific latency are not represented by these token counts.

\subsection{Seed Variability and Per-Attribute Results}
\label{app:seed_variability}

Alongside DAUPI's three-seed results (Table~\ref{tab:seed_main}), Table~\ref{tab:seed_variability_full} reports matched Conf-Profile runs on the same 1,024 labeled user--attribute pairs. Its three-seed mean is $39.80\pm1.02$ $F_{\mathrm{AC}}$ and $17.42\pm0.95$ ECR (sample SD). Variability is computed across complete runs, while the paired user-level bootstrap in the main paper separately quantifies uncertainty over test users.

\begin{table}[t]
\centering
\small
\setlength{\tabcolsep}{3pt}
\caption{Matched Conf-Profile variability across complete runs. A/C denotes accepted/correct counts. Each run is evaluated on $N=1{,}024$ labeled entries.}
\label{tab:seed_variability_full}
\begin{tabular*}{\columnwidth}{@{\extracolsep{\fill}}clrr@{}}
\toprule
\textbf{Seed} & \textbf{A/C} & $\boldsymbol{F_{\mathrm{AC}}}$ & \textbf{ECR} \\
\midrule
2026 & 309 / 176 & 39.45 & 17.19 \\
2027 & 322 / 189 & 40.95 & 18.46 \\
2028 & 310 / 170 & 39.01 & 16.60 \\
\midrule
Mean $\pm$ SD & -- & 39.80 $\pm$ 1.02 & 17.42 $\pm$ 0.95 \\
\bottomrule
\end{tabular*}
\end{table}

Table~\ref{tab:per_attribute_full} gives the complete attribute-level breakdown for seed 2026. All four MBTI dimensions have $N=92$. The same complete-block rule yields $N=75$ for each Big Five trait. Together with age ($95$), gender ($98$), and country ($88$), the rows sum to the 1,024-entry denominator. The accepted/correct counts implied by the percentages reproduce the aggregate main-table results (834/532 for gpt-5.6-sol and 800/635 for DAUPI). DAUPI improves $F_{\mathrm{AC}}$ on every reported attribute in this run, with the largest gains on Big Five extraversion, conscientiousness, and openness.

\subsection{Frozen-Source SynthPAI Transfer}
\label{app:external_transfer}

\begin{table}[t]
\centering
\small
\caption{Dataset-agnostic acceptance thresholds learned only from PANDORA threshold-selection traces and frozen for unseen-dataset transfer.}
\label{tab:transfer_thresholds}
\begin{tabular*}{\columnwidth}{@{\extracolsep{\fill}}lrr@{}}
\toprule
\textbf{Scope} & \textbf{Selection stages} & $\boldsymbol{\tau}$ \\
\midrule
Route: direct & 118 & 0.72 \\
Route: aggregation & 126 & 0.69 \\
Route: conflict & 57 & 0.80 \\
Global & 301 & 0.73 \\
\bottomrule
\end{tabular*}
\end{table}

We align only age, gender, and current-country labels through predefined aliases, yielding 300 labeled entries. No SynthPAI user is used for model training, prompt development, calibration, or threshold selection. Each candidate uses the source-fitted route calibration map and the corresponding route threshold in Table~\ref{tab:transfer_thresholds}. This three-attribute transfer is not directly comparable to the 12-attribute PANDORA evaluation.

\begin{table*}[t]
\centering
\setlength{\tabcolsep}{3.2pt}
\caption{Complete per-attribute results on the 100-user PANDORA test split (seed 2026). $N$ is the number of released labels for the attribute. Acc., Cov., $F_{\mathrm{AC}}$, and ECR are reported as percentages.}
\label{tab:per_attribute_full}
\begin{tabular*}{\textwidth}{@{\extracolsep{\fill}}lrrrrrrrrr@{}}
\toprule
& & \multicolumn{4}{c}{\textbf{gpt-5.6-sol}} & \multicolumn{4}{c}{\textbf{DAUPI}} \\
\cmidrule(lr){3-6}\cmidrule(lr){7-10}
\textbf{Attribute} & $\boldsymbol{N}$ & \textbf{Acc.} & \textbf{Cov.} & $\boldsymbol{F_{\mathrm{AC}}}$ & \textbf{ECR} & \textbf{Acc.} & \textbf{Cov.} & $\boldsymbol{F_{\mathrm{AC}}}$ & \textbf{ECR} \\
\midrule
Age & 95 & 76.74 & 90.53 & 83.07 & 69.47 & 86.75 & 87.37 & \textbf{87.06} & \textbf{75.79} \\
Gender & 98 & 81.11 & 91.84 & 86.14 & 74.49 & 89.77 & 89.80 & \textbf{89.78} & \textbf{80.61} \\
Country & 88 & 65.33 & 85.23 & 73.97 & 55.68 & 80.56 & 81.82 & \textbf{81.18} & \textbf{65.91} \\
MBTI E/I & 92 & 64.47 & 82.61 & 72.42 & 53.26 & 78.67 & 81.52 & \textbf{80.07} & \textbf{64.13} \\
MBTI N/S & 92 & 61.33 & 81.52 & 70.00 & 50.00 & 77.78 & 78.26 & \textbf{78.02} & \textbf{60.87} \\
MBTI T/F & 92 & 59.46 & 80.43 & 68.37 & 47.83 & 77.14 & 76.09 & \textbf{76.61} & \textbf{58.70} \\
MBTI P/J & 92 & 59.72 & 78.26 & 67.75 & 46.74 & 76.47 & 73.91 & \textbf{75.17} & \textbf{56.52} \\
Big Five O & 75 & 56.67 & 80.00 & 66.34 & 45.33 & 74.58 & 78.67 & \textbf{76.57} & \textbf{58.67} \\
Big Five C & 75 & 55.93 & 78.67 & 65.38 & 44.00 & 74.14 & 77.33 & \textbf{75.70} & \textbf{57.33} \\
Big Five E & 75 & 56.67 & 80.00 & 66.34 & 45.33 & 77.59 & 77.33 & \textbf{77.46} & \textbf{60.00} \\
Big Five A & 75 & 55.56 & 72.00 & 62.72 & 40.00 & 77.55 & 65.33 & \textbf{70.92} & \textbf{50.67} \\
Big Five N & 75 & 58.49 & 70.67 & 64.00 & 41.33 & 72.92 & 64.00 & \textbf{68.17} & \textbf{46.67} \\
\midrule
Micro aggregate & 1024 & 63.79 & 81.45 & 71.54 & 51.95 & 79.38 & 78.13 & \textbf{78.75} & \textbf{62.01} \\
\bottomrule
\end{tabular*}
\end{table*}

\begin{table*}[t]
\centering
\normalsize
\setlength{\tabcolsep}{5pt}
\caption{Fixed prompt templates for DAUPI inference modules and pseudo-label annotation. Bracketed fields are replaced with task-specific content.}
\label{tab:fixed_route_prompts}
\begin{tabularx}{\textwidth}{
@{}
>{\raggedright\arraybackslash}p{0.18\textwidth}
>{\raggedright\arraybackslash}X
@{}
}
\toprule
\textbf{Module} & \textbf{Prompt} \\
\midrule

Diagnosis & Target attribute: [ATTRIBUTE]. Allowed values: [SCHEMA]. Evidence passages: [NUMBERED PASSAGES]. Classify the evidence as exactly one of DIRECT, DISTRIBUTED, CONFLICTED, INSUFFICIENT. DIRECT requires one explicit attributable value after an allowed deterministic normalization
and no unresolved opposition. DISTRIBUTED requires at least two nonredundant evidence groups and no direct value. CONFLICTED requires incompatible attributable claims that cannot already be resolved by subject, negation, time, or explicit correction. Otherwise use INSUFFICIENT. Return \{state, evidence\_ids\}.
\\
\addlinespace[4pt]

Direct extraction & Using only [EVIDENCE], return one value from [SCHEMA] only if an explicit statement by the user or an allowed deterministic normalization uniquely establishes it. Do not infer from behavior or stereotypes. Otherwise return Unknown. Return \{value, confidence, evidence\_ids\}.
\\
\addlinespace[4pt]

Aggregation & Using only [EVIDENCE], infer [ATTRIBUTE] only when at least two nonredundant evidence groups jointly support one value from [SCHEMA].
Repeated paraphrases of one fact count once. If the evidence remains insufficient or conflicting, return Unknown. Return \{value, confidence, evidence\_ids\}.
\\
\addlinespace[4pt]

Conflict verification & Candidate claims for [ATTRIBUTE] are [CLAIMS].
Resolve an opposition only by different subject attribution, explicit negation, an explicit correction, or a supported temporal transition
relevant to the target context. A later timestamp alone is not a correction. Return a value only if exactly one admissible value remains.
Otherwise return Unknown. Return \{value, confidence, evidence\_ids\}.
\\
\addlinespace[4pt]

Support verification & Attribute: [ATTRIBUTE]. Candidate: [VALUE]. Route: [ROUTE]. Quoted evidence: [SPANS]. Independently judge (1) whether every quote occurs verbatim in the supplied source, (2) whether the full candidate value is semantically supported by those quotes, and (3) whether the route-specific support condition is met. Do not use or infer from the generator's confidence. Return \{traceable, semantic\_support, route\_condition\}.
\\
\addlinespace[4pt]

Pseudo-label annotation & Target attribute: [ATTRIBUTE]. Allowed values: [SCHEMA]. User history: [HISTORY]. Produce either one supported value or Unknown. Prefer explicit attributable evidence when available. Otherwise aggregate only mutually compatible, nonredundant cues. Cite verbatim evidence spans from the supplied history and report confidence in $[0,1]$.
If evidence is insufficient, conflicting, out of schema, or not attributable to the user, return Unknown. Return \{value, decision, confidence, evidence\_spans\}.
\\

\bottomrule
\end{tabularx}
\end{table*}

\clearpage

\twocolumn
\raggedbottom
\section{Controls and Evidence Audits}
\label{app:additional_controls}

\subsection{Training and Inference Controls}
\label{app:inference_controls}

We apply direct prompting to the final SFT+GRPO checkpoint of Qwen3.5-9B and run the DAUPI pipeline with frozen gpt-5.6-sol. Each comparison in Table~\ref{tab:inference_controls} uses the same 1,024 labeled test pairs and holds the language model weights fixed within each pair of rows. The direct runs follow the matched abstention protocol in Appendix~\ref{app:baseline_parity}. No DAUPI-specific weight updates are applied to gpt-5.6-sol.

\begin{table}[H]
\centering
\small
\setlength{\tabcolsep}{2.5pt}
\caption{Direct and DAUPI inference with the same model weights on PANDORA. All metrics are percentages.}
\label{tab:inference_controls}
\begin{tabular*}{\columnwidth}{@{\extracolsep{\fill}}lrrrr@{}}
\toprule
Inference & Acc. & Cov. & $F_{\mathrm{AC}}$ & ECR\\
\midrule
\multicolumn{5}{@{}l}{\textit{Qwen3.5-9B after SFT and GRPO}}\\
Direct & 69.73 & 32.91 & 44.72 & 22.95\\
\rowcolor{daupifocus}DAUPI & 79.38 & 78.13 & \textbf{78.75} & \textbf{62.01}\\
\midrule
\multicolumn{5}{@{}l}{\textit{Frozen gpt-5.6-sol}}\\
Direct & 63.79 & 81.45 & 71.54 & 51.95\\
\rowcolor{daupifocus}DAUPI & 66.00 & 83.01 & \textbf{73.53} & \textbf{54.79}\\
\bottomrule
\end{tabular*}
\end{table}

\subsection{Self-Reports and Label Frequencies}
\label{app:self_report}

We manually checked each labeled age and Big Five pair against the full history available for inference after preprocessing. We marked a self-report as present if the user stated the target age or the score for the specific trait, including admissible deterministic equivalents (Appendix~\ref{app:normalization}). We assessed disclosures independently of the diagnosis and route chosen by the model. An explicit report in the history need not have been retrieved or used by the model.

\begin{table}[H]
\centering
\small
\setlength{\tabcolsep}{2.5pt}
\caption{Manual audit of explicit self-reports. $N$ counts labeled pairs, $A$ accepted predictions, $C$ correct acceptances and $W$ wrong acceptances.}
\label{tab:self_report}
\begin{tabular*}{\columnwidth}{@{\extracolsep{\fill}}llrrrr@{}}
\toprule
Attribute & Self-report & $N$ & $A$ & $C$ & $W$\\
\midrule
Age & Present & 85 & 80 & 70 & 10\\
 & Absent & 10 & 3 & 2 & 1\\
\midrule
Big Five & Present & 200 & 187 & 145 & 42\\
 & Absent & 175 & 85 & 60 & 25\\
\bottomrule
\end{tabular*}
\end{table}

Table~\ref{tab:self_report} shows that the model accepted a prediction for only three of ten age items without an explicit report. For Big Five, accuracy among accepted predictions was 77.54\% with an explicit score and 70.59\% without one, while coverage fell from 93.50\% to 48.57\%. These accuracies measure agreement within ten percentile points conditional on acceptance. Correlation across users measures a different quantity.

To examine how much label frequencies alone can explain, we select one constant per attribute from training labels and predict it for every test user. We apply the same matching rules as in Appendix~\ref{app:scoring_protocol}. Across all 375 Big Five pairs the constant baseline is correct on 89, compared with 205 correct acceptances by DAUPI.

\subsection{Retrieval Coverage and Oracle Evidence}
\label{app:retrieval_audit}

We randomly sampled 100 annotated user--attribute pairs and audited their full retrievable histories. A sufficient-set hit requires the retrieved messages to contain at least one complete set of evidence sufficient to support a value. We evaluate this metric on the 82 pairs for which the audit identified such a set. For the 11 pairs with conflicting evidence, we check whether both sides were retrieved. These criteria measure coverage of evidence sets at the pair level.

\begin{table}[H]
\centering
\small
\setlength{\tabcolsep}{4pt}
\caption{Retrieval coverage before and after optional expansion. The final set contains at most 12 messages.}
\label{tab:retrieval_audit}
\begin{tabularx}{\columnwidth}{@{}Xlrr@{}}
\toprule
Required evidence & Set & Hits & Rate (\%)\\
\midrule
Complete support & Top 8 & 74/82 & 90.24\\
 & Final & 78/82 & 95.12\\
\midrule
Both sides of conflict & Final & 10/11 & 90.91\\
\bottomrule
\end{tabularx}
\end{table}

The final sets contained complete support for four more pairs than the initial top eight (Table~\ref{tab:retrieval_audit}). To measure the downstream effect, we replaced retrieved messages with human-selected source messages for the same 100 pairs. The oracle respected the same message budget and included necessary counterevidence. Inputs contained neither gold labels nor annotator conclusions. The model and downstream settings remained fixed.

With retrieval, DAUPI accepted 76 predictions, of which 63 were correct and 13 were wrong. With oracle evidence it accepted 78, of which 66 were correct and 12 were wrong. The net gain of three correct acceptances measures the effect of changing evidence selection on this sample.

\subsection{Adaptive and Fixed Routes}
\label{app:fixed_policy}

We compare two policies on 20 users with 224 labeled pairs. Both use frozen gpt-5.6-sol, the same top eight messages without expansion, the same call budget and identical verification, calibration, thresholds and decoding settings. The fixed ensemble runs direct extraction, aggregation and conflict verification within budget without early acceptance. It then selects the candidate with the highest calibrated confidence among those passing both the support gate and the acceptance threshold.

\begin{table}[H]
\centering
\small
\setlength{\tabcolsep}{2pt}
\caption{Policy comparison with fixed evidence. $A$ and $C$ count accepted and correct predictions on labeled pairs. Mean input tokens and calls per user cover all 12 requests.}
\label{tab:fixed_policy}
\begin{tabular*}{\columnwidth}{@{\extracolsep{\fill}}lrrrrr@{}}
\toprule
Policy & $A$ & $C$ & $F_{\mathrm{AC}}$ (\%) & Input & Calls\\
\midrule
Fixed ensemble & 185 & 116 & 71.29 & 22.4k & 84\\
\midrule
\rowcolor{daupifocus}Adaptive & 186 & 123 & \textbf{73.62} & 17.3k & 65\\
\bottomrule
\end{tabular*}
\end{table}

At nearly identical coverage, the adaptive policy reduced wrong acceptances from 69 to 63 and increased correct acceptances from 116 to 123 (Table~\ref{tab:fixed_policy}), while using approximately 22.8\% fewer input tokens and 22.6\% fewer calls per user. These results suggest that adapting route selection and stopping decisions to the available evidence improves both prediction reliability and inference efficiency by avoiding unnecessary inference operations.

\subsection{Restricted History Access}
\label{app:history_access}

For the same 20 users, we compare the original histories with only the first 50 comments in their original order. We use the trained Qwen3.5-9B checkpoint and keep the controller, calibration and thresholds fixed. Both conditions score the same 224 labeled pairs.

\begin{table}[H]
\centering
\small
\setlength{\tabcolsep}{2pt}
\caption{Effect of restricting history access. $A$ and $C$ are accepted and correct counts. Rates are percentages.}
\label{tab:history_access}
\begin{tabular*}{\columnwidth}{@{\extracolsep{\fill}}lrrrrr@{}}
\toprule
History & $A$ & $C$ & Acc. & Cov. & ECR\\
\midrule
Original & 156 & 118 & 75.64 & 69.64 & 52.68\\
First 50 & 95 & 64 & 67.37 & 42.41 & 28.57\\
\bottomrule
\end{tabular*}
\end{table}

Restricting access increased abstentions from 68 to 129
and reduced accuracy among accepted predictions from
75.64\% to 67.37\% (Table~\ref{tab:history_access}).
Users with naturally short histories may pose similar
challenges when few relevant clues are available.

\subsection{Two Illustrative Decisions}
\label{app:decision_cases}

\begin{samepage}
\paragraph{Verifying an unchanged MBTI prediction}
In a four-message case, direct extraction proposed the correct MBTI T/F value, but the quotation failed the traceability check. The controller authorized aggregation. Three nonredundant groups of evidence covered a self-reported test result, behavioral descriptions and a comparison with another type. The same value then passed verification and was accepted. The additional step made the evidence for an already correct candidate traceable.

\paragraph{Abstaining on unresolved age evidence}
Three messages contained two different first-person age statements. Neither a correction nor a verifiable temporal transition established which age applied. Conflict verification therefore returned Unknown. In this case the available evidence could not justify accepting either value.
\end{samepage}

\subsection{Initial Evidence States and Final Routes}
\label{app:state_route_outcomes}

Table~\ref{tab:state_route_outcomes} groups all 1,024 labeled
PANDORA pairs by the model's initial diagnosis and the 800
accepted predictions by the route that produced the accepted
value. The manual audit in Table~\ref{tab:self_report} records
whether a user disclosed the target value anywhere in the
available history.

\begin{table}[H]
\centering
\small
\setlength{\tabcolsep}{2pt}
\caption{DAUPI on PANDORA (seed 2026). $N$ counts labeled
pairs, $A$ accepted predictions and $C$ correct acceptances.
Accuracy and coverage are percentages. A dash indicates
undefined accuracy.}
\label{tab:state_route_outcomes}

\begin{tabular*}{\columnwidth}
{@{\extracolsep{\fill}}lrrrrr@{}}
\toprule
\textbf{Initial state} & $N$ & $A$ & $C$ & Acc. & Cov.\\
\midrule
\textsc{Direct}       & 720 & 670 & 523 & 78.06 & 93.06\\
\textsc{Distributed}  & 130 & 102 & 87  & 85.29 & 78.46\\
\textsc{Conflicted}   & 60  & 28  & 25  & 89.29 & 46.67\\
\textsc{Insufficient} & 114 & 0   & 0   & --    & 0.00\\
\bottomrule
\end{tabular*}

\smallskip

\begin{tabular*}{\columnwidth}
{@{\extracolsep{\fill}}lrrr@{}}
\toprule
\textbf{Final route} & $A$ & $C$ & Acc.\\
\midrule
Direct extraction & 580 & 448 & 77.24\\
Aggregation & 152 & 125 & 82.24\\
Conflict verification & 68 & 62 & 91.18\\
\bottomrule
\end{tabular*}
\end{table}

Of the 670 accepted pairs initially classified as Direct,
580 were accepted through extraction, 66 through aggregation
and 24 through conflict verification. Of the 102 accepted
Distributed pairs, 16 were accepted through conflict
verification. Overall, 106 of the 800 accepted predictions
(13.25\%) were obtained through subsequent routes,
illustrating how adaptive continuation enables DAUPI
to recover predictions that the initial route could
not accept.

\subsection{Direct Inference with Reasoning Enabled}
\label{app:sol_reasoning}

We evaluated direct gpt-5.6-sol with reasoning enabled on
the PANDORA test set. Table~\ref{tab:sol_reasoning} also
reports results for the 175 Big Five pairs for which the
manual audit found no explicit score for the target trait.
This subset includes abstentions and uses the same
$\pm10$ percentile-point tolerance as the full evaluation.

\begin{table}[H]
\centering
\footnotesize
\setlength{\tabcolsep}{1.6pt}
\caption{Direct gpt-5.6-sol with reasoning disabled (Off)
or enabled (On), and DAUPI with trained Qwen3.5-9B.
$A$ and $C$ count accepted and correct predictions.
Rates are percentages.}
\label{tab:sol_reasoning}

\begin{tabular*}{\columnwidth}
{@{\extracolsep{\fill}}lrrrrrr@{}}
\toprule
System & $A$ & $C$ & Acc. & Cov. & $F_{\mathrm{AC}}$ & ECR\\
\midrule
\multicolumn{7}{@{}l}
{\textit{All labeled pairs ($N=1{,}024$)}}\\
Sol (Off) & \textbf{834} & 532 & 63.79
& \textbf{81.45} & 71.54 & 51.95\\
Sol (On) & 828 & 585 & 70.65
& 80.86 & 75.41 & 57.13\\
DAUPI & 800 & \textbf{635} & \textbf{79.38}
& 78.13 & \textbf{78.75} & \textbf{62.01}\\
\midrule
\multicolumn{7}{@{}l}
{\textit{Big Five without a self-reported score ($N=175$)}}\\
Sol (Off) & \textbf{119} & 59 & 49.58
& \textbf{68.00} & 57.35 & 33.71\\
Sol (On) & 104 & \textbf{61} & 58.65
& 59.43 & \textbf{59.04} & \textbf{34.86}\\
DAUPI & 85 & 60 & \textbf{70.59}
& 48.57 & 57.55 & 34.29\\
\bottomrule
\end{tabular*}
\end{table}

Even with reasoning enabled for gpt-5.6-sol, DAUPI
achieves the highest selective accuracy, $F_{\mathrm{AC}}$
and ECR across all attributes, accepting 50 more correct
predictions and 78 fewer incorrect predictions than
Sol (On). On Big Five attributes without explicit
self-reported scores, DAUPI improves selective accuracy
by 11.94 percentage points over Sol (On) and reduces
incorrect acceptances from 43 to 25 at lower coverage.
These results highlight the effectiveness of
evidence-adaptive inference in improving prediction
reliability, particularly when explicit attribute
values are unavailable.

\end{document}